\documentclass[letterpaper]{article} % DO NOT CHANGE THIS
\usepackage[]{aaai2027}  % DO NOT CHANGE THIS
\usepackage[hyphens]{url}  % DO NOT CHANGE THIS
\usepackage{graphicx} % DO NOT CHANGE THIS
\usepackage{natbib}  % DO NOT CHANGE THIS AND DO NOT ADD ANY OPTIONS TO IT
\usepackage{caption} % DO NOT CHANGE THIS AND DO NOT ADD ANY OPTIONS TO IT
\usepackage{algorithm}
\usepackage{algorithmic}

\usepackage{booktabs}

\usepackage{amsmath}
\usepackage{amssymb}
\usepackage{mathtools}
\usepackage{amsthm}

\theoremstyle{plain}
\newtheorem{theorem}{Theorem}[section]

\newtheorem{lemma}[theorem]{Lemma}
\newtheorem{corollary}[theorem]{Corollary}
\theoremstyle{definition}

\theoremstyle{remark}

\title{Bayesian Optimisation: Which Constraints Matter?}
\author{
    Juan Ungredda\textsuperscript{\rm 1}, Xietao Wang Lin\textsuperscript{\rm 2}, Max Butler\textsuperscript{\rm 2}, James Town\textsuperscript{\rm 2}, Alma Rahat\textsuperscript{\rm 3}\\ Hemant Kumar Singh\textsuperscript{\rm 4}, Juergen Branke\textsuperscript{\rm 2}
}
\affiliations{
\textsuperscript{\rm 1}ESTECO Engineering, Trieste, Italy;
\textsuperscript{\rm 2}University of Warwick, UK\\
\textsuperscript{\rm 3}University of New South Wales, Canberra, Australia;
\textsuperscript{\rm 4}Loughborough University, UK\\
ungredda@esteco.com,\{Xietao.Wang-Lin, Max.Butler, James.P.Town\}@warwick.ac.uk, a.rahat@lboro.ac.uk, hemant.singh@unsw.edu.au, juergen.branke@wbs.ac.uk
}

\begin{document}

\maketitle

\begin{abstract}
Bayesian optimisation has proven to be a powerful approach for expensive global black-box optimisation problems. Various approaches exist that can also handle black-box constraints. While most such algorithms assume that the objective and all constraints are evaluated jointly, in many real-world problems constraints can be evaluated independently, differ substantially in cost, and may not all be active at the optimum. We address this setting by introducing decoupled constrained Knowledge Gradient (dcKG), a principled acquisition framework that extends the constrained Knowledge Gradient to the expected information gain of evaluating individual constraints or the objective. Empirical evaluations on a range of analytical benchmarks and practical problems from engineering and machine learning domains demonstrate that our approach outperforms or is competitive with existing coupled as well as decoupled baselines, particularly in problems with redundant constraints or heterogeneous evaluation costs.
\end{abstract}

 \begin{links}
     \link{Code}{https://github.com/xietao-wanglin/Decoupled_BO}
 \end{links}

\section{Introduction}

Many real-world optimisation problems involve objective and constraint
functions that are expensive to evaluate, whether due to computational
cost or financial expense. For example, optimising an aerofoil
shape often requires repeated computational fluid dynamics simulations,
each of which can take several hours~\cite{morita2022applying}. Most work in constrained optimisation assumes that the objective and all constraints are
evaluated jointly, such that a single experiment or simulation returns
all function values. In many practical settings, however,
the objective and constraints are evaluated independently, often
using separate experiments or computational models, with different evaluation costs
and learning difficulty. Decoupling these evaluations therefore allows the optimisation
process to allocate its limited resources more selectively, focusing on
the sources that are most informative for identifying the optimal
feasible solution.
Decoupled evaluations arise in many real-world applications. For example, in crashworthiness design each impact case needs a separate Finite Element simulation~\citep{long2025surrogate}; in NAS, latency, energy, and prediction error calculations may be decoupled \citep{li2021iclr-hwnasbench,iqbal2023flexibo}; in battery-material design, conductivity and stability come from separate simulations of different cost~\citep{suzuki2020icml-multiobjective}.
Decoupled constraints are related to decoupled objectives (e.g., \citet{buckingham2025knowledge}) but pose different challenges as constraints enter multiplicatively, not additively, which leads to the chicken-and-egg problem discussed later.

Bayesian optimisation~(BO) is widely used for expensive black-box
optimisation problems~\cite{shahriari2015taking}. It typically combines
a probabilistic surrogate model, most commonly a Gaussian process~(GP),
with an acquisition function that balances exploitation and
exploration~\cite{de2021greed}. Starting from an initial design,  BO iteratively selects new
evaluation points through an acquisition function, updates the surrogate, and continues until the
available budget is exhausted. Two acquisition functions particularly
relevant here are expected improvement~(EI), introduced by
\citet{mockus:ei} and popularised through Efficient Global
Optimisation~\citep{Jones1998EfficientFunctions_2}, and the Knowledge
Gradient~(KG)~\citep{Scott2011TheRegression_2}. While EI selects points
according to their expected improvement over the current best sampled solution,
KG accounts for the expected impact of a new observation on the best
posterior objective value.

Constrained Bayesian optimisation typically models each constraint with a separate GP and uses the resulting posteriors to estimate the probability of feasibility~\citep{amini2024constrained}. Constrained expected improvement~(cEI) weights EI by this probability~\citep{Schonlau1998GlobalModels_2,Gardner2014BayesianConstraints_2}, while constrained Knowledge Gradient~(cKG) extends KG to account directly for feasibility~\citep{Ungredda2024BayesianProblems_2}. For decoupled evaluations, where the objective and constraints may be queried independently~\citep{Gelbart2014BayesianConstraints_2}, PESC selects the source and location expected to reduce uncertainty about the constrained optimum~\citep{Hernandez-Lobato2015PredictiveConstraints_2}. More recently, UCB-D selects a candidate within an optimistic feasible region and queries either the objective or the most critical constraint, depending on whether objective uncertainty or constraint-violation risk dominates~\citep{Nguyen2024OptimisticConstraints_2}.

Although UCB-D provides a simple exploration strategy, its acquisition rule does not explicitly quantify how an observation is expected to affect the quality of the final recommendation. PESC and dcKG instead offer complementary value-of-information perspectives, i.e., PESC values reductions in uncertainty about the identity of the constrained optimiser, whereas dcKG values the expected benefit of an additional observation for the maximum based on the posterior means. In practice, however, PESC requires a comparatively elaborate approximation pipeline, including sampling constrained optima, solving sampled optimisation problems, and applying expectation propagation to approximate conditional predictive distributions. Its source-wise separability also relies on a factorisation approximation. This introduces substantial implementation challenges and computational overhead, motivating the partial-update approximations proposed in the original work to trade accuracy for speed~\citep{Hernandez-Lobato2015PredictiveConstraints_2}.

We therefore introduce decoupled constrained Knowledge Gradient~(dcKG), a cost-aware acquisition framework that determines both where to evaluate and whether to sample the objective, an individual constraint, or a coupled subset of sources. We derive deterministic and differentiable approximations and establish finite-domain consistency under source-specific homoscedastic Gaussian noise. Our experiments show that the KG formulation is competitive across the considered benchmarks and can provide substantial gains when sources differ in relevance, cost, or learning difficulty.

\section{Problem Definition}
\label{sec:prob}

Let $x \in \mathcal{X} \subset \mathbb{R}^d$ be a $d$-dimensional design vector, and let $c_k:\mathcal{X}\rightarrow\mathbb{R}$, for $k\in\{1,\dots,K\}$, denote a set of $K$ constraint functions. The objective is to maximise a function $f:\mathcal{X}\rightarrow\mathbb{R}$. Formally, we seek
\begin{equation}
x^* =
\operatorname*{arg\,max}_{x\in\mathcal{X}}
f(x)
\;\text{s.t.}\;
c_k(x)\leq 0,
\quad
\forall k=1,\dots,K.
\end{equation}
The true feasible set is therefore
\(
F \coloneqq
\{x\in\mathcal{X}:c_k(x)\leq 0,\;k=1,\dots,K\},
\)
which we assume to be non-empty.

We allow each source---the objective or any individual constraint---to be observed with source-specific homoscedastic Gaussian noise. In particular, an evaluation of the objective at $x$ returns
\(
y_0(x)=f(x)+\epsilon_0,
\)
while an evaluation of constraint $k$ returns
\(
y_k(x)=c_k(x)+\epsilon_k,
\)
where
\(
\epsilon_k\sim\mathcal{N}(0,\sigma_{\epsilon,k}^2),
\)
for $k\in\{1,\dots,K\}$. The noise variance may differ across sources and may be zero for deterministic sources. We assume that observation noise is independent across sources and evaluations. 

We denote the cost of evaluating the objective by $b_0$ and the cost of evaluating constraint $k$ by $b_k$. The cost of one \emph{coupled} evaluation of the objective and all constraints is therefore
\(
\sum_{k=0}^{K} b_k.
\)
The total computational expense incurred during optimisation is obtained by summing the costs of all objective and constraint evaluations performed. 

We assume a total budget of $B$. Once this budget is exhausted, the algorithm recommends a design vector $x_r$. The quality of this recommendation is assessed relative to the true optimum $x^*$. If $x_r$ is feasible, its quality is measured by the difference in objective value between $x^*$ and $x_r$. If $x_r$ is infeasible, its quality is instead measured relative to a value $M$, which is the fitness assigned to an infeasible solution, set below the worst feasible objective. This measure, referred to as the \emph{opportunity cost (OC)}, is defined as
\begin{equation}
\text{OC}(x_r)=
\begin{cases}
f(x^*)-f(x_r), & x_r\in F,\\
f(x^*)-M, & x_r\notin F.
\end{cases}
\label{eq:OC}
\end{equation}

$M$ may be set by an expert to an appropriate fixed value as part of the problem definition, or derived using the minimum surrogate-model estimate of the objective function over the design space~\cite{Letham2019ConstrainedExperiments_2,Ungredda2024BayesianProblems_2}.

\section{Methodology}

In this section, we propose dcKG, a cost-aware value-of-information policy that explicitly scores the benefit of evaluating the objective or individual constraints.

\subsection{Surrogate and Feasibility Models}

The initial design points are evaluated 
with the objective
and all constraints evaluated jointly. Subsequent evaluations are
decoupled, so each source may contain a different number of observations
collected at different locations. For each source, an independent GP model is trained using its corresponding dataset
\(
D_k=\{(x_k^i,y_k^i)\}_{i=1}^{n_k},
\qquad k=0,\ldots,K.
\)
Conditioning on \(D_k\), the latent GP posterior for source \(k\) has
mean \(\mu_k(x)\) and covariance \(C_k(x,x')\), given by
\begin{equation}
\begin{aligned}
\mu_k(x)
&=
\boldsymbol{\kappa}(x,X_k)^\top
\widetilde K_k^{-1}Y_k,
\\
C_k(x,x')
&=
\kappa(x,x')
-
\boldsymbol{\kappa}(x,X_k)^\top
\widetilde K_k^{-1}
\boldsymbol{\kappa}(X_k,x').
\end{aligned}
\label{eq:gp_posterior}
\end{equation}
The corresponding posterior variance and standard deviation are
\(
v_k(x)=C_k(x,x),
s_k(x)=\sqrt{v_k(x)}
\). Here, \(X_k=(x_k^i)_{i=1}^{n_k}\) denotes the locations at which source
\(k\) has been evaluated, \(Y_k=(y_k^i)_{i=1}^{n_k}\in\mathbb{R}^{n_k}\)
is the corresponding vector of observations, and
\(K_{X_kX_k}\in\mathbb{R}^{n_k\times n_k}\) is the covariance matrix
constructed using the kernel function
\(\kappa\). Thus,
\(
\widetilde K_k
=
K_{X_kX_k}+\sigma_{\epsilon,k}^{2}I
\)
accounts for the source-specific observation-noise variance.

For constraint $k$, the posterior probability of feasibility is
\[
\mathrm{PF}_k(x)
=
\Pr\!\left(c_k(x)\leq 0\mid D_k\right)
=
\Phi\!\left(
-\frac{\mu_k(x)}
{s_k(x)}
\right),
\]
where $\Phi$ is the standard Normal cumulative distribution function.
Since the constraints are modelled independently, the overall
probability of feasibility is
\begin{equation}
\mathrm{PF}(x)
=
\prod_{k=1}^{K}\mathrm{PF}_k(x).
\label{eq:prob_feasibility}
\end{equation}

All surrogate models use Matérn-$5/2$ kernels, with 
hyperparameters and source-specific noise variances estimated by
maximising the marginal likelihood using L-BFGS-B.

\subsection{Predictive Performance}

Let $t$ index the sequential source-selection decisions, with $t=0$
corresponding to the state immediately after the initial design. 
Given the data collected up to decision $t$, the estimated performance
of a candidate solution $x$ is
\[
G^t(x)
=   
\mu_f^t(x)\text{PF}^t(x)
+
M\bigl(1-\text{PF}^t(x)\bigr),
\]
where $\mu_f^t$ is the posterior mean of the objective model and
$\text{PF}^t$ is the posterior probability of feasibility. The current
recommendation and its estimated performance are
\begin{equation}
x_r^t
=
\arg\max_{x\in\mathcal{X}}G^t(x),
\qquad
G_\star^t=G^t(x_r^t).
\label{eq:recommendation}
\end{equation}

$G^t$ provides a common decision metric that aggregates the
information collected independently from the objective and constraint
sources. Although the source-specific datasets may differ in size and
evaluation locations, their posterior beliefs are combined to assess every candidate on a shared
scale that accounts jointly for predicted objective performance and
feasibility. This allows dcKG to translate heterogeneous decoupled
observations into a single recommendation and to quantify the value of
each prospective source evaluation through its expected effect on that
recommendation.

\subsection{Decoupled Constrained Knowledge Gradient (dcKG)}

As the acquisition function for selecting the next evaluation point, we
use the one-step lookahead improvement in predicted performance obtained
by conditioning on an additional observation at a candidate location
$x_{t+1}$.

In the decoupled setting, this observation may correspond either to
evaluating the objective, $(x,y_0)^{t+1}$, or to evaluating a single
constraint, $(x,y_k)^{t+1}$. Conditioning on such an observation produces
an updated posterior distribution for the evaluated source, with
posterior mean $\mu_{k}^{t+1}$ and posterior variance
$v_{k}^{t+1}$, computed via Eq.~\ref{eq:gp_posterior}. This, in turn,
induces an updated performance function $G^{t+1}(x)$ and corresponding
best predicted performance $G_*^{t+1}$. The improvement resulting from
the evaluation is therefore
\(
G_*^{t+1}-G^{t+1}(x_r^t),
\)
where $x_r^t$ denotes the current recommended solution. By marginalising
over the possible outcomes $y_{0,t+1}$ or $y_{k,t+1}$, we obtain an
expected improvement that quantifies the acquisition value of augmenting
the current collection of source-specific datasets with an evaluation at
$x_{t+1}$.

To formalise this, let $S_{t+1}\subseteq\{0,\ldots,K\}$ denote the set
of sources evaluated at decision $t+1$. For a source-specific dcKG
proposal, only one source is evaluated, such that $S_{t+1}=\{k\}$. The
resulting acquisition function, referred to as decoupled constrained
Knowledge Gradient (dcKG), is defined as follows.

\begin{equation}
\label{eq:dckg}
\begin{aligned}
\text{dcKG}^k(x)
&=
\mathbb{E}\Big[
G^{t+1}_{*}
- G^{t+1}(x_r^t)
\;\Big|\;
\substack{
x_{t+1}=x \\
S_{t+1}=\{k\}
}
\Big].
\end{aligned}
\end{equation}

Here, $k\in\{0,\ldots,K\}$, with $\text{dcKG}^0(x)$ corresponding to
the KG value obtained by sampling the objective function. The
expectation is taken only with respect to the predictive posterior of
the source being evaluated, while the posteriors of all other sources
are kept fixed. After optimisation, the resulting acquisition value is
divided by the corresponding sampling cost $b_k$ before being compared
with the other proposals.

Optimising the $K+1$ source-specific acquisitions independently can
suffer from the ``chicken-and-egg'' pathology identified by
\citet{Gelbart2014BayesianConstraints_2}. Consider a problem with a
single objective and constraint, where the currently known feasible
region is well explored but the global optimum lies in an undiscovered
region of $\mathcal{X}$. Sampling only the objective does not improve
the model of $\text{PF}(x)$, so the potential improvement in objective
value may not exceed the current best estimate in the well-explored
region. Conversely, sampling only the constraint does not reveal the
potential benefit of obtaining better objective observations. The
objective estimate therefore remains close to its prior, causing the
acquisition function to concentrate on the already known region.

Thus, we retain a coupled cKG proposal that jointly evaluates the
objective and constraints whose feasibility remains uncertain at its
selected location. After optimising cKG at $x_c^\star$, its source set is
defined as
\(
S_{t+1}^{c}
=
\{0\}\cup\mathcal{K}(x_c^\star)
\) where,
\[
\qquad
\mathcal{K}(x_c^\star)
=
\left\{
k\in\{1,\ldots,K\}:
\mathrm{PF}_k^t(x_c^\star)<1-\delta
\right\},
\]
thereby omitting constraints already predicted feasible with high
confidence. Thus,
$x_c^\star$ yields two coupled proposals, evaluating $S_{t+1}^{c}$ or
all sources, which compete with the $K+1$ source-specific proposals.

\subsection{Efficient dcKG Computation}
\label{sec:efficient_dckg}

A closed-form expression for Eq.~\ref{eq:dckg} is not available. Thus we construct a deterministic and differentiable approximation.

\paragraph{Reparameterisation.}

For each source, the posterior following a hypothetical evaluation at $x_{t+1}$ can be expressed as a deterministic function of a standard normal variable $Z \sim \mathcal{N}(0,1)$~\cite{Scott2011TheRegression_2}. Specifically,

\begin{equation}
\begin{aligned}
\mu^{t+1}_{k}(x)
&= \mu^{t}_{k}(x)
+ \tilde{\sigma}^{t}_{k}(x,x_{t+1}) Z,
\\
v^{t+1}_{k}(x)
&= v^{t}_{k}(x)
- \bigl(\tilde{\sigma}^{t}_{k}(x,x_{t+1})\bigr)^2,
\end{aligned}
\label{eq:reparam}
\end{equation}
where \(Z\sim\mathcal{N}(0,1)\) and
\(
\tilde{\sigma}^{t}_{k}(x,x_{t+1})
=
\frac{C^{t}_{k}(x,x_{t+1})}
{\sqrt{v^{t}_{k}(x_{t+1})+\sigma_{\epsilon,k}^{2}}}.
\)
Here, $\sigma_{\epsilon,k}^{2}$ denotes the observation-noise variance
associated with the source, and
$s_k^{t+1}(x)=\sqrt{v_k^{t+1}(x)}$.

Consequently, a fantasised landscape
$G^{t+1}(x';x_{t+1},Z)$ is determined by a candidate sampling location
$x_{t+1}$ and a standard-normal realisation $Z$.

\paragraph{Jointly optimised discretisation.}
Solving a continuous inner optimisation problem for every realisation of $Z$ is computationally expensive and limits the scalability of the approach \cite{Balandat2020BoTorch:Optimization, Ungredda2022EfficientOptimization_2}. We therefore restrict all inner maximisations to a discretisation of the design space $X_d=\{x'_1,\dots,x'_{n_d}\}$ whose points are treated as additional optimisation variables. Each point in $X_d$ is constrained to lie within the original bounds of the problem. 
The resulting acquisition function is deterministic and differentiable with respect to both the candidate sampling location $x_{t+1}$ and the discretisation $X_d$. 
We therefore solve the joint optimisation problem
\[
\max_{\substack{x_{t+1} \in  \mathcal{X}, X_d \in \mathcal{X}^{n_d}}}
\mathrm{dcKG}^{k}(x_{t+1},X_d)
\]

using multi-start L-BFGS. The acquisition function is implemented in PyTorch, and gradients with respect to both $x_{t+1}$ and the points in $X_d$ are propagated using automatic differentiation. 
This enables the optimiser to jointly adapt the candidate sampling location and the discretisation points towards regions that maximise the fantasised landscapes. The discretisation $X_d$ is initialised using the maximisers of Thompson-style realisations of $G^{t+1}$, generated using the same values of $Z$ employed within the acquisition function.

\paragraph{Objective source.}
Evaluating the objective leaves all constraint posteriors---and hence
$\text{PF}$---unchanged, such that
$\text{PF}^{t+1}=\text{PF}^{t}$. Substituting the reparameterised
objective posterior into the fantasised performance function gives
\begin{equation}
\begin{aligned}
G^{t+1}(x';x_{t+1},Z)
&=
\alpha(x')+\beta(x')Z,
\end{aligned}
\label{eq:linear_objective_fantasy}
\end{equation}
where
\begin{equation}
\begin{aligned}
\alpha(x')
&=
\mu^{t}_{f}(x')\,\text{PF}^{t}(x')
+
M\bigl(1-\text{PF}^{t}(x')\bigr),
\\
\beta(x')
&=
\tilde{\sigma}^{t}_{f}(x',x_{t+1})
\,\text{PF}^{t}(x').
\end{aligned}
\label{eq:objective_linear_coefficients}
\end{equation}
Hence, for each $x'\in X_d$, the fantasised performance is an
affine function of the standard normal variable $Z$, with intercept
$\alpha(x')$ and slope $\beta(x')$.

Over $X_d$, the expectation of
the maximum of this family of affine functions can be evaluated
exactly using the discrete Knowledge Gradient upper-envelope
construction~\cite{Scott2011TheRegression_2}. We denote this operation
by
\begin{equation}
\begin{aligned} 
\text{KG}_d(
\boldsymbol{\alpha},
\boldsymbol{\beta};
\alpha_{\mathrm{ref}})
&=
\mathbb{E}_{Z}\!\left[
\max_{x'\in X_d}
\left\{
\alpha(x')+\beta(x')Z
\right\}
\right]
-
\alpha_{\mathrm{ref}},
\end{aligned}
\label{eq:discrete_kg_operator}
\end{equation}
where $\boldsymbol{\alpha}$ and $\boldsymbol{\beta}$ collect the
intercepts and slopes associated with the points in $X_d$.
Since $x_r$ is the current recommendation, the acquisition value
associated with evaluating the objective is therefore

\begin{equation}
\text{dcKG}^{0}(x_{t+1},X_d)
=
\text{KG}_d\!\left(
\boldsymbol{\alpha},
\boldsymbol{\beta};
\alpha(x_r)
\right).
\label{eq:dckg_objective}
\end{equation}
The expectation is therefore computed exactly over the continuous
standard-normal variable $Z$, without fantasy sampling or numerical
integration. The optimised value is divided by $b_0$ before comparison
with the other proposals.

\paragraph{Coupled source (cKG).}
For cKG, the objective and all constraint models are updated jointly.
We generate $n_c$ fixed Sobol standard-normal vectors
$\mathbf{Z}^{(i)}\in\mathbb{R}^{K}$ and fixed throughout the acquisition function optimisation. Specifically, Sobol points in
$(0,1)^K$ are mapped componentwise through the inverse standard-normal
cumulative distribution function. A fixed seed is used, and the resulting vectors are held constant
throughout acquisition-function optimisation. Each
$\mathbf{Z}^{(i)}$ fixes the constraint component of
Eq.~\ref{eq:reparam} and yields an updated feasibility function
$\text{PF}^{t+1,(i)}$.

Conditioned on
$\mathbf{Z}^{(i)}$, the argument of the expectation of Eq.~\ref{eq:dckg} is linear in the
objective variable $Z$, with coefficients defined as in
Eq.~\ref{eq:objective_linear_coefficients}, but with $\text{PF}^{t}$ replaced by
$\text{PF}^{t+1,(i)}$. The conditional expectation over $Z$ is
therefore evaluated exactly using the same discrete Knowledge
Gradient construction, while only the outer expectation over the
constraint realisations is approximated over $X_d$:
\begin{equation}
\text{cKG}(x_{t+1}, X_d)
=
\frac{1}{n_c}
\sum_{i=1}^{n_c}
\text{KG}_d\!\left(
\mathbf{\alpha}^{(i)},
\mathbf{\beta}^{(i)};
\alpha^{(i)}(x_r)
\right).
\label{eq:formulation_hybrid}
\end{equation}

After optimising Eq.~\ref{eq:formulation_hybrid}, let
$(x_c^\star,X_{d,c}^\star)$ denote its maximiser.
For the subset proposal, $\text{cKG}_{S}$ sets
$\tilde{\sigma}_k^t=0$ in Eq.~\ref{eq:reparam} for every
$k\notin\mathcal{K}(x_c^\star)$, so their $\text{PF}_k^t$ stay fixed,
and reuses $\mathbf{Z}^{(i)}$ without re-optimisation. Both coupled
values are evaluated at $(x_c^\star,X_{d,c}^\star)$, giving the scores
$\text{cKG}_{S}^\star=\text{cKG}_{S}/b_c$ and
$\text{cKG}_{\mathrm{all}}^\star=\text{cKG}/b_{\mathrm{all}}$, with
$b_c=b_0+\sum_{k\in\mathcal{K}(x_c^\star)}b_k$ and
$b_{\mathrm{all}}=\sum_{k=0}^{K}b_k$.

\paragraph{Constraint sources.}
Evaluating the $k$-th constraint leaves the objective posterior mean
unchanged, $\mu^{t+1}_f=\mu^{t}_f$, and does not affect the feasibility
probabilities of the remaining constraints, such that
$\text{PF}^{t+1}_j=\text{PF}^{t}_j$ for all $j\neq k$. The fantasised
probability of feasibility therefore factorises as
\begin{equation}
\begin{aligned}
\text{PF}^{t+1}(x';x_{t+1},Z_k)
&=
\Phi\!\left(
-\frac{\mu^{t+1}_{k}(x')}
{s^{t+1}_{k}(x')}
\right)\times
\prod_{j\neq k}\text{PF}^{t}_j(x'),
\end{aligned}
\label{eq:pf_factorisation}
\end{equation}

where $\mu^{t+1}_k$ and $v^{t+1}_k$ are given by
Eq.~\ref{eq:reparam}. In this case, $Z_k$ enters
Eq.~\ref{eq:dckg} nonlinearly through $\Phi$, and the linear structure
required by the discrete Knowledge Gradient computation no longer
holds. We therefore approximate the expectation using the fixed,
equally weighted standard-normal quantiles
\[
Z_k^{(i)}
=
\Phi^{-1}\!\left(
\frac{i-\frac{1}{2}}{n_y}
\right),
\qquad
i=1,\ldots,n_y.
\]
These points correspond to the midpoints of $n_y$ equal-probability
intervals under the standard Normal distribution. This gives
\begin{equation}
\begin{aligned}
\text{dcKG}^{k}(x_{t+1}, X_d)
&=
\frac{1}{n_y}
\sum_{i=1}^{n_y}
\Bigl[
\max_{x'\in X_d}
G^{t+1}\bigl(
x';x_{t+1},Z_k^{(i)}
\bigr)
\\
&\hspace{1.4cm}
-
G^{t+1}\bigl(
x_r;x_{t+1},Z_k^{(i)}
\bigr)
\Bigr].
\end{aligned}
\label{eq:dckg_approx_constraint}
\end{equation}
Since the same quantiles are used throughout acquisition-function
optimisation, Eq.~\ref{eq:dckg_approx_constraint} is deterministic and
differentiable with respect to $(x_{t+1},X_d)$. Its optimised value is
divided by $b_k$ before comparison with the other proposals. More
details are provided in Supplementary~\ref{Appendix:Parameters_details}.

\subsection{dcKG Algorithm}
At each iteration, dcKG independently optimises the $K+1$
source-specific acquisitions and the coupled cKG alternative in their
unnormalised form. The optimised values are then divided by their
sampling costs and compared. The proposal with the largest cost-normalised value is
selected. The complete procedure is given in
Algorithm~\ref{alg:dckg} in Supplementary~\ref{app:dckg_algorithm}.

Supplementary~\ref{app:consistency} establishes global consistency for an
exact finite-domain version of dcKG under source-specific homoscedastic
Gaussian noise. Under the stated assumptions, dcKG---with cKG---almost
surely recommends a globally optimal feasible candidate for all sufficiently large source-selection
decisions. An ablation study in Supplementary~\ref{app:ablation_details}
shows that removing the coupled proposal slows convergence and increases
both median OC and variability, with some runs stagnating
at the same relatively high value.

\section{Experiments}
\label{sec:results}

We compare dcKG against the coupled constrained BO methods cKG
\cite{Ungredda2024BayesianProblems_2} and cEI
\cite{Schonlau1998GlobalModels_2,Gardner2014BayesianConstraints_2},
and the decoupled method UCB-D
\cite{Nguyen2024OptimisticConstraints_2}. We also include
UCB-C as the coupled counterpart of UCB-D. PESC
\cite{Hernandez-Lobato2015PredictiveConstraints_2} uses its original Spearmint
implementation. This implementation was unstable during the
experiments and frequently terminated before completion, and would
require substantial modification to accommodate the software
dependencies and evaluation interfaces of the practical benchmarks.
Each experiment is repeated over 40 independent runs. Further implementation details are provided in
Supplementary~\ref{Appendix:Parameters_details}. 
The implementations of dcKG, cKG, and cEI are available on GitHub.%\footnote{The code for this paper is available at https://github.com/xietao-wanglin/Decoupled_BO}.

\subsection{Synthetic Benchmark Problems}

We consider three constrained optimisation problems: Mystery, constrained Branin, and Test Function~2~\cite{Sasena2002FlexibilityApproximations_2,Ungredda2024BayesianProblems_2}. Mystery and constrained Branin each contain a single nonlinear constraint that is active at the optimum, while Test Function~2 contains three constraints, of which two are active at the optimum. Although these benchmark functions are available in closed form and can be evaluated at negligible computational cost, this analytical information is not used by the optimisation algorithms. Instead, the objective and constraints are treated as black-box functions that are learned solely from sampled observations. The complete mathematical formulations are provided in Supplementary~\ref{Appendix:testfuncs}.

Figure~\ref{fig:synthetic_combined} (Top) reports the median
opportunity cost and interquartile range. On Mystery
and constrained Branin, dcKG, cKG, and cEI achieve broadly comparable
performance. Both problems contain only one constraint, which is active
at the optimum, so decoupling provides limited opportunity to avoid
uninformative evaluations, i.e., learning the optimal feasible solution
requires accurately modelling both the objective and the constraint.

A clearer advantage emerges on Test Function~2, where $c_2$ is inactive
at the optimum and has a simple linear structure that can be learned
quickly. As shown in Fig.~\ref{fig:synthetic_combined} (Bottom), dcKG
assigns almost no additional evaluations to $c_2$ and instead
concentrates its budget on the objective and the active constraints,
particularly $c_3$. The coupled baselines cEI and cKG cannot exploit
this distinction because every selected location requires evaluating
all sources. Consequently, dcKG attains a lower
opportunity cost on this problem. The PESC variants converge more slowly,
while UCB-C and UCB-D exhibit high variability and do not consistently
identify a feasible solution.

These results indicate that the benefit of decoupling increases with the
number of constraints that provide little information about the optimal
feasible solution. To demonstrate this effect more clearly we also tested a  modified
Mystery problem with eight redundant constraints, and observe that dcKG
assigns no evaluations to the redundant sources beyond initialisation and
achieves a substantially wider performance gap over the coupled
baselines; see the results in Supplementary~\ref{app:redundant_constraints}.

\begin{figure}[!ht]
    \includegraphics[width=0.95\linewidth]{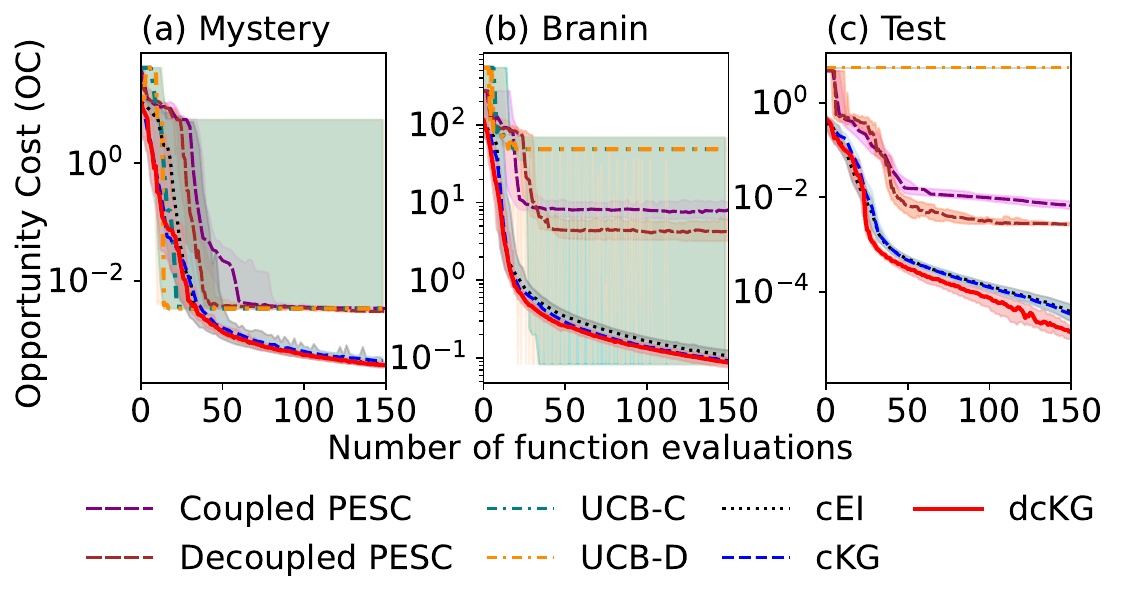}

    \vspace{0.2em}

    \includegraphics[width=0.95\linewidth]{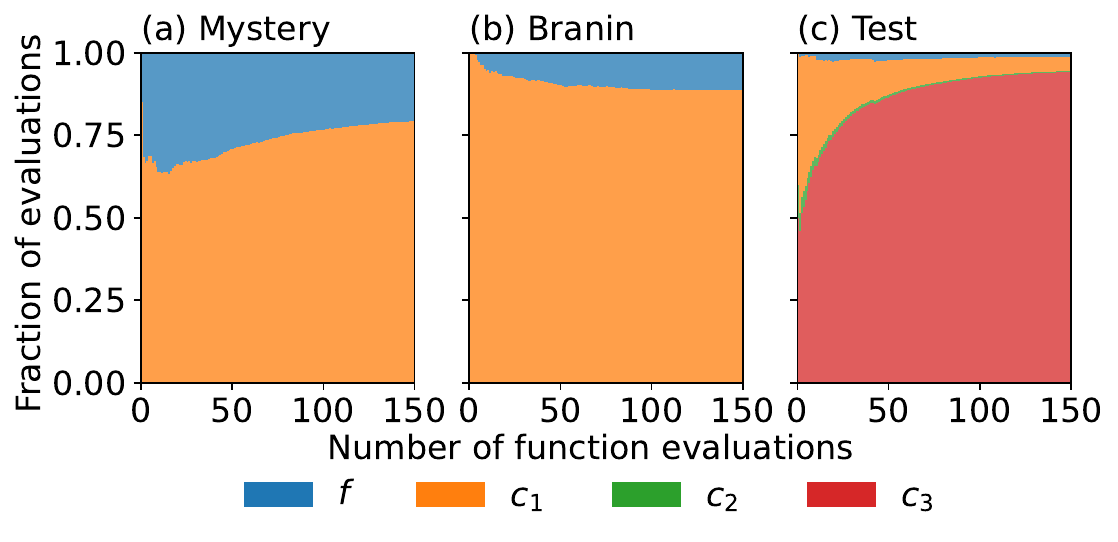}

    \caption{
    Top: OC vs number of function evaluations.
    Bottom: cumulative evaluations for each function using dcKG.
    \textbf{(a)} Mystery, \textbf{(b)} Constrained Branin, \textbf{(c)} Test Function~2.}
    \label{fig:synthetic_combined}
\end{figure}

\subsection{Noisy Sources}

We construct three noisy variants of Test Function~2 in which the
objective and, in turn, one of the three original constraints
is observed with source-specific homoscedastic noise. Two constant
redundant constraints are additionally included, one of which is strongly
noisy. The complete noise configurations are reported in
Supplementary~\ref{app:test_func_2}.

Figure~\ref{fig:stochastic_benchmark} (Top) shows that dcKG attains the
lowest opportunity cost when either $c_1$ or $c_2$ is noisy. When $c_3$
is noisy, all methods converge to substantially worse
solutions. This is explained by the geometry of the problem: $c_3$
defines a shallow active boundary separating two competing feasible
regions, so observation noise makes the global and inferior local
solutions difficult to distinguish. A
geometric analysis is provided in Supplementary~\ref{app:c3_noise_geometry}.

This behaviour is consistent with
Fig.~\ref{fig:synthetic_combined} (Bottom--c), where dcKG already
allocates the largest fraction of its budget to $c_3$. Accurately
learning this boundary is therefore central to locating the optimal
feasible solution, and corrupting it has a disproportionate effect on
performance.

Figure~\ref{fig:stochastic_benchmark} (Bottom) shows that dcKG
generally increases the evaluation frequency of a constraint when that
source is noisy. The increase is smaller for $c_3$ because it already
receives a large fraction of the budget in the noise-free setting.
Neither redundant constraint is sampled after initialisation, including
the strongly noisy one.

\begin{figure}[t]
    \centering
    \includegraphics[width=0.95\linewidth]
    {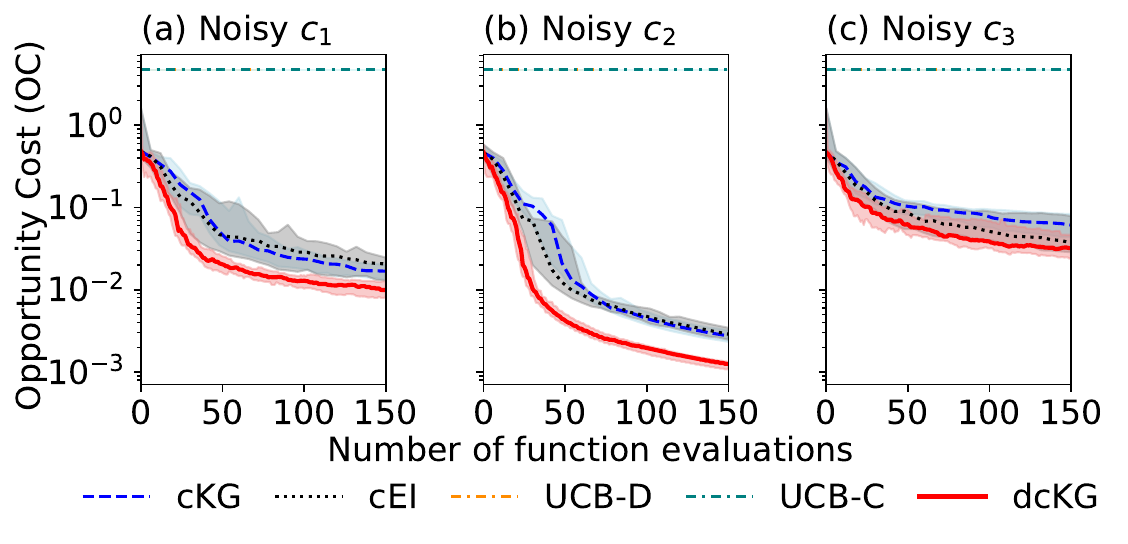}

    \vspace{0.2em}

    \includegraphics[width=0.95\linewidth]
    {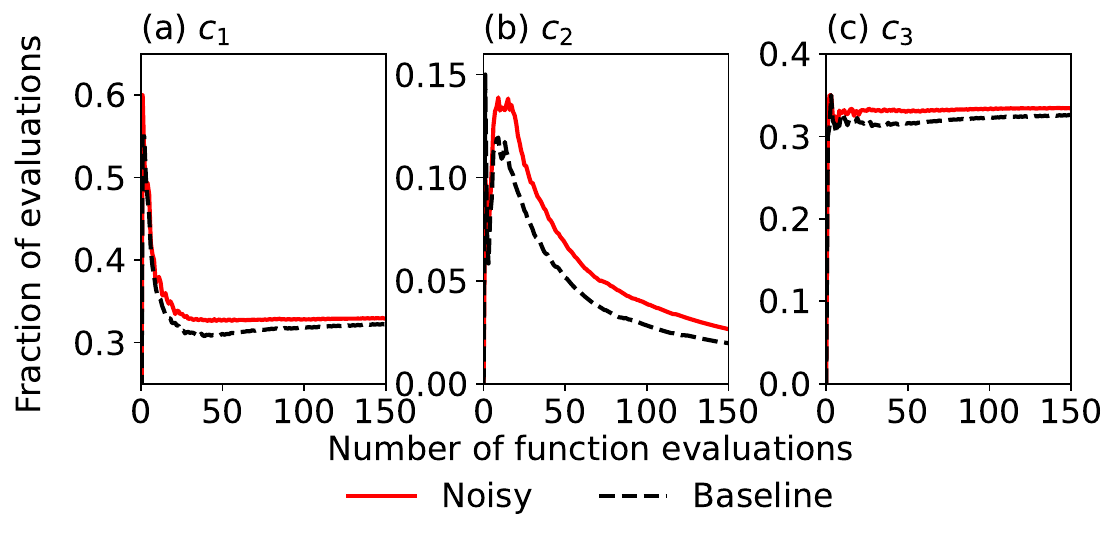}

    \caption{
    \textbf{Top:} OC vs the number of function
    evaluations when $c_1$, $c_2$, or $c_3$ is the noisy
    constraint.
    \textbf{Bottom:} Fraction of dcKG evaluations allocated under the three noise configurations. Each panel
    corresponds to one evaluated constraint.
    }
    \label{fig:stochastic_benchmark}
\end{figure}

\subsection{Heterogeneous Costs}
\label{sec:heterogeneous_costs}

To investigate heterogeneous evaluation costs, we consider four scenarios of Test
Function~2 in which the objective or one
of the three constraints costs five units to evaluate, while the
remaining sources cost one unit each. Results for the Mystery and
constrained Branin problems are given in
Supplementary~\ref{app:heterogeneous_costs}.

Figure~\ref{fig:test_costs} shows that dcKG attains the lowest final median
opportunity cost under all four cost configurations, although the
magnitude of the improvement depends strongly on which source is
expensive. The largest benefit occurs when $b_2=5$. Since $c_2$ is inactive at
the optimum, dcKG can assign relatively few evaluations to this source,
whereas the coupled methods incur its cost at every sampled location.
When the objective is expensive ($b_0=5$), dcKG also provides a small improvement. When either
active constraint is expensive ($b_1=5$ or $b_3=5$), the three methods
perform more similarly. These results show that cost-aware decoupling is most beneficial when some
expensive sources provide little additional information.

\begin{figure}[t]
    \centering
    \includegraphics[width=0.95\linewidth]{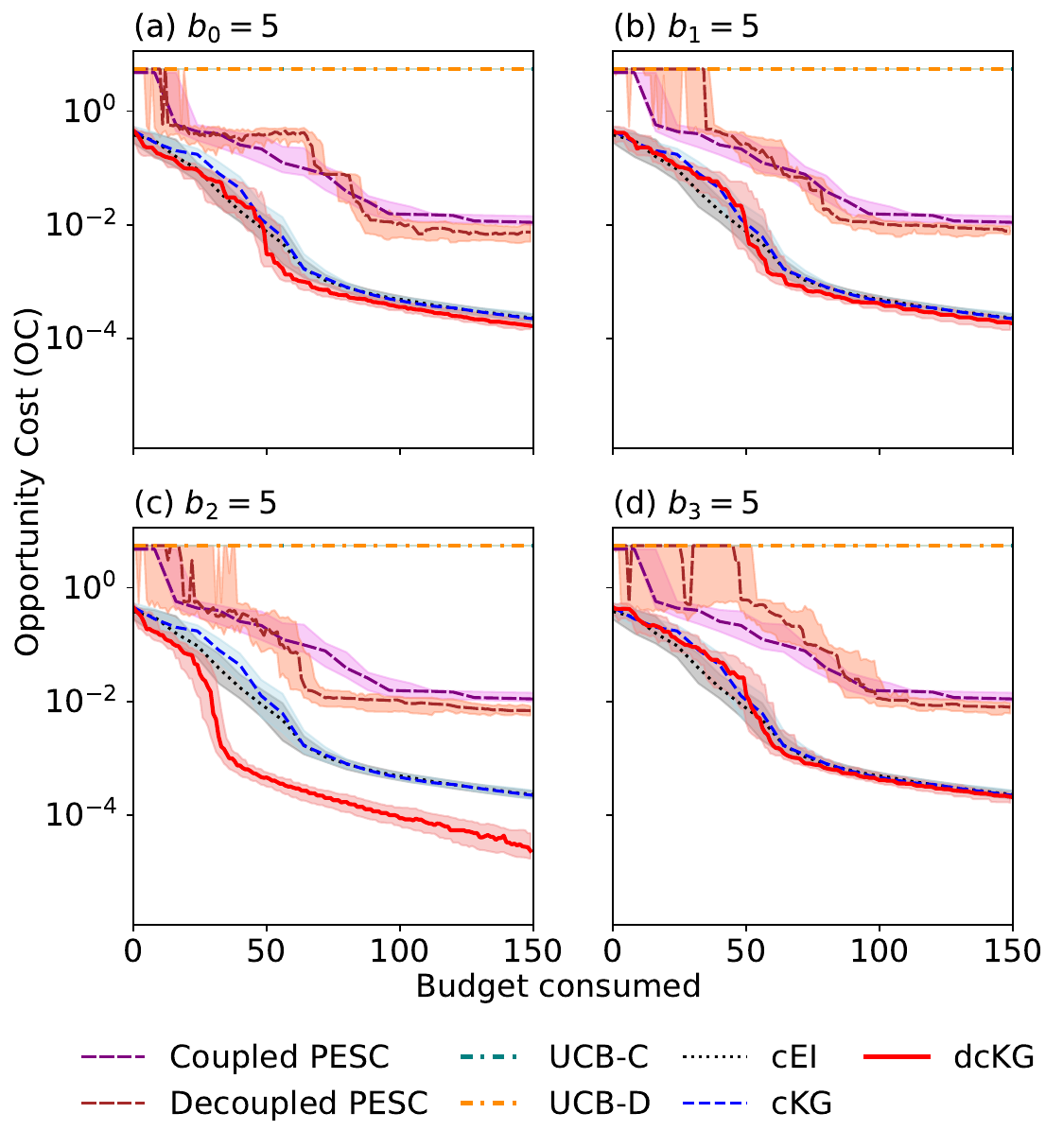}
    \caption{Test Function~2: OC vs budget consumed
    under heterogeneous evaluation costs.
    \textbf{(a)} $b_0=5$;
    \textbf{(b)} $b_1=5$;
    \textbf{(c)} $b_2=5$;
    \textbf{(d)} $b_3=5$.
    All other source costs are set to $1$.}
    \label{fig:test_costs}
\end{figure}

\subsection{Engineering benchmarks}

We consider two constrained engineering design problems: the four-dimensional pressure-vessel problem, which minimises material and manufacturing cost subject to four constraints, and the seven-dimensional speed-reducer problem, which minimises component weight subject to eleven constraints. Both contain mixed-variable design spaces and nonlinear geometric or mechanical constraints. Under the adopted bounds, the pressure-vessel constraint $c_4$ is globally redundant, while the speed-reducer constraints $c_7$ and $c_9$ are satisfied throughout the admissible design space. Complete formulations are given in Supplementary~\ref{app:pressure_vessel}-\ref{app:speed_reducer}.

\begin{figure}[t]
    \centering
    \includegraphics[width=0.95\linewidth]{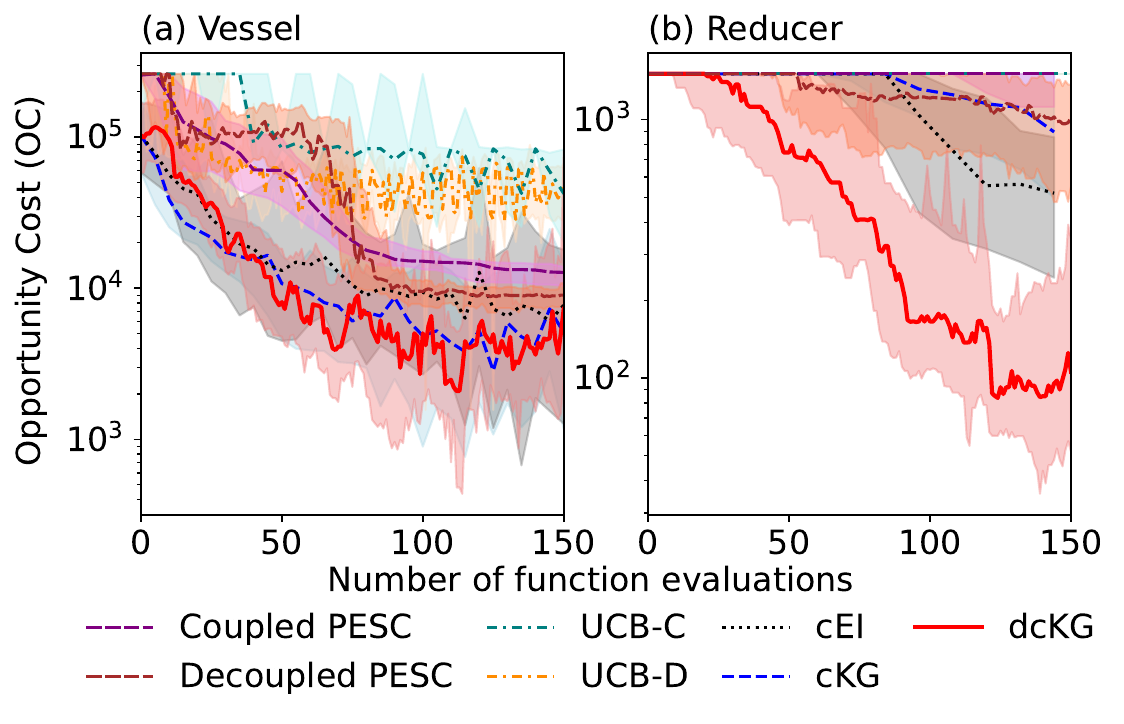}

    \vspace{0.2em}

    \includegraphics[width=0.95\linewidth]{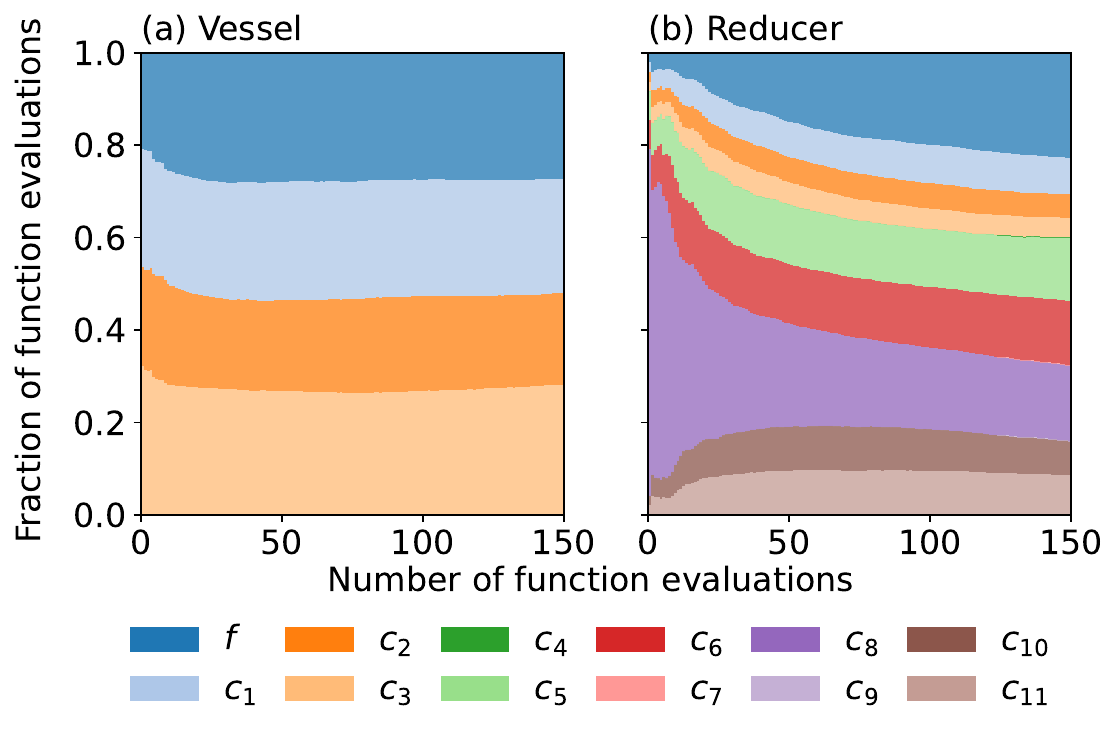}

    \caption{
    Top: OC vs number of evaluations.
    Bottom: cumulative evaluations for each function using dcKG}
    \label{fig:engineering_benchmarks}
\end{figure}

For the pressure-vessel problem,
Fig.~\ref{fig:engineering_benchmarks}(Top--a) shows that dcKG, cKG, cEI and PESC all reduce the opportunity cost, while the UCB-based methods
stagnate quickly. dcKG converges most rapidly and attains the
lowest final median opportunity cost. Fig.~\ref{fig:engineering_benchmarks}(Bottom--a) shows that its source allocation
is distributed
among the objective and the first three constraints, while essentially
no additional evaluations are assigned to the redundant constraint
$c_4$ after initialisation.

Fig.~\ref{fig:engineering_benchmarks}(Top--b) shows that the advantage of dcKG is more pronounced for the speed reducer. Its opportunity cost
begins to decrease rapidly after approximately $40$ evaluations and
remains below those of all competing methods. cEI identifies improved solutions considerably later, while
cKG and PESC makes more limited progress and the UCB-based methods remain close
to their initial performance. The allocation in
Fig.~\ref{fig:engineering_benchmarks}(Bottom--b) shows that the
 redundant constraints $c_7$ and
$c_9$ are never sampled, allowing evaluations to be directed towards more informative sources.

\subsection{Machine-learning benchmarks}

We consider two constrained machine-learning problems. The CNN benchmark optimises five discrete hyperparameters of a two-layer network trained on the CIFAR-10 dataset~\cite{Nguyen2024OptimisticConstraints}, maximising validation accuracy given ten class-recall constraints. The modified BOLT benchmark~(DMO) optimises a two-stage language-model data curriculum, maximising MATH-500 performance subject to two black-box constraints defined by minimum IFEval and MBPP+ scores. Formulations are in
 Supplementary~\ref{app:cnn}-\ref{app:bolt}.

\begin{figure}[t]
    \centering
    \includegraphics[width=0.95\linewidth]{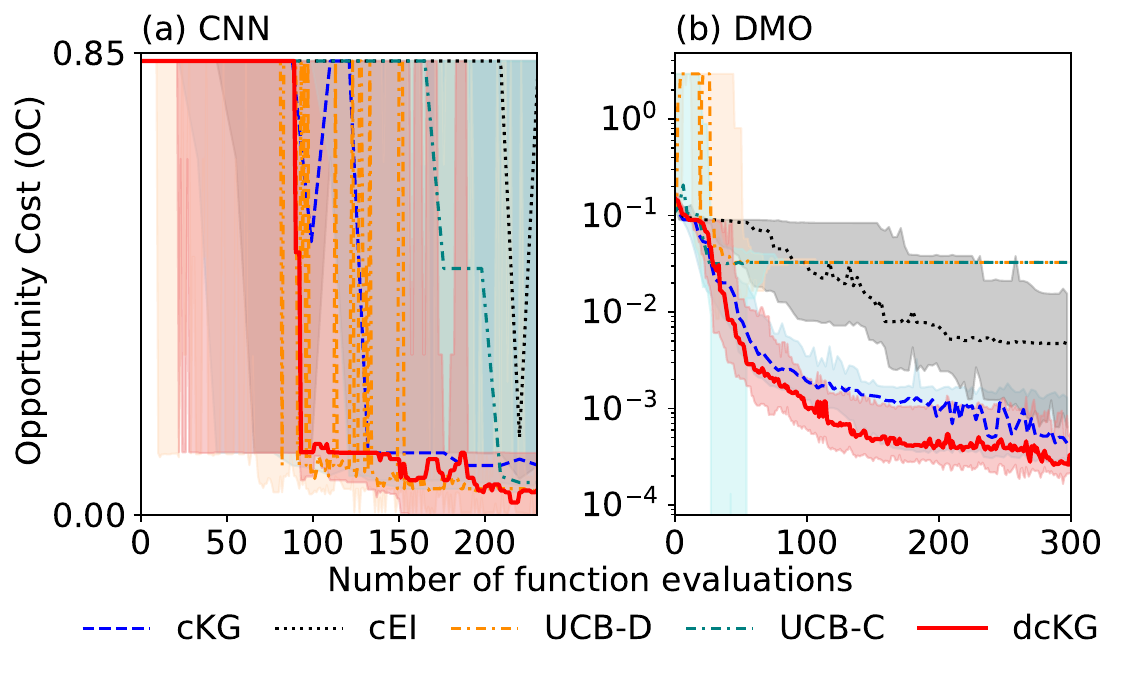}

    \vspace{0.2em}

    \includegraphics[width=0.95\linewidth]{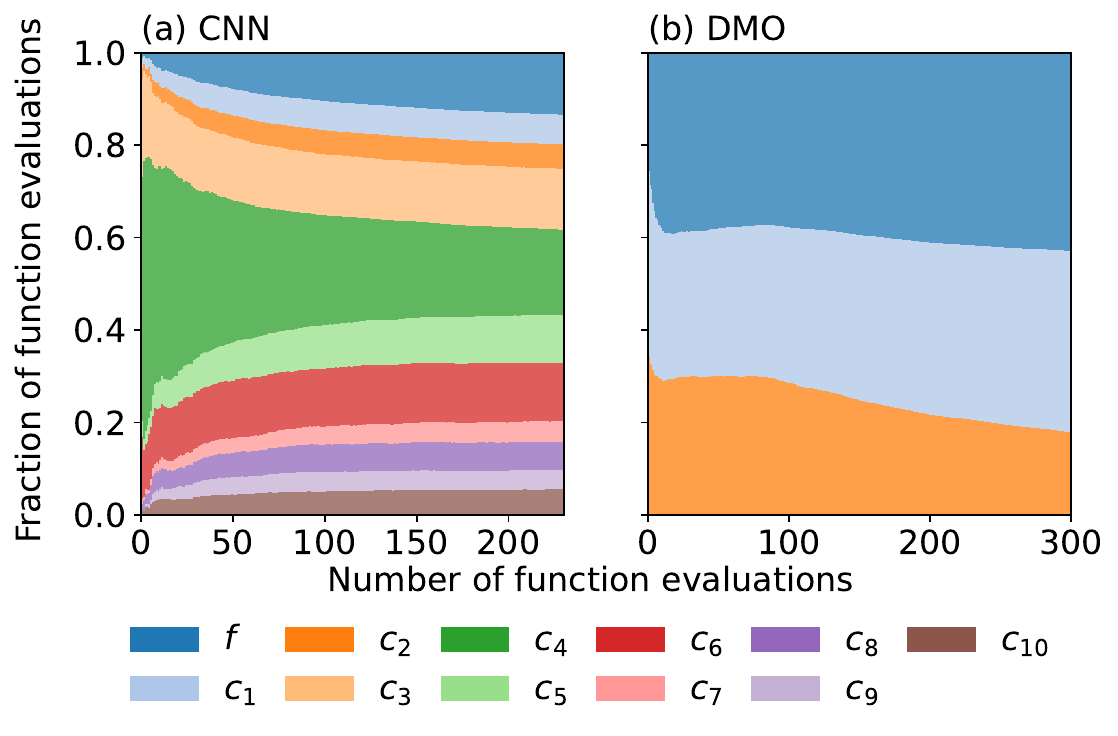}

    \caption{
    Top: OC vs number of evaluations.
    Bottom: cumulative evaluations for each function using dcKG}
    \label{fig:machine_learning_benchmarks}
\end{figure}

For the CNN benchmark,
Fig.~\ref{fig:machine_learning_benchmarks}(Top--a) shows that dcKG
leaves the infeasibility penalty after approximately $35$--$45$
evaluations and subsequently approaches zero opportunity cost. The
remaining methods identify feasible, high-performing configurations
either considerably later or only in a subset of runs, resulting in
large variability and median performance that remains close
to the infeasibility penalty. The allocation in
Fig.~\ref{fig:machine_learning_benchmarks}(Bottom--a) shows that a small subset
of the class-recall constraints receives most evaluations, while several
constraints receive comparatively little budget.

For the modified BOLT benchmark, Fig.~\ref{fig:machine_learning_benchmarks}(Top--b) shows that dcKG and cKG initially reduce the
opportunity cost, but dcKG attains the lowest median from
approximately $50$ evaluations onwards. cEI improves more
slowly and remains substantially higher, while UCB-C and UCB-D plateau
early. Fig.~\ref{fig:machine_learning_benchmarks}(Bottom--b) shows that all three sources continue to receive evaluations under dcKG, confirming
that both constraints remain relevant. The allocation shows that the objective and $c_1$ receive increasing fractions of
the budget, while the relative allocation to $c_2$ decreases. Thus,
decoupling remains beneficial even when no source can be discarded.

It is also worth noting that dcKG’s allocation and posterior offer useful diagnostics to feed back to engineers. For instance: (i) constraints that are no longer queried are irrelevant to the decision and are candidates for removal or reformulation, saving expensive simulations; (ii) constraints that keep being queried near the incumbent are the design drivers, where relaxing a requirement or improving a model pays off most; (iii) per-constraint feasibility probabilities and the value of information of each source quantify this. A caveat is that low allocation means ``irrelevant given current beliefs'', not provably redundant.

\section{Conclusion and Further Work}
\label{sec:con}

We introduced decoupled constrained Knowledge Gradient (dcKG), a
cost-aware value-of-information framework for constrained Bayesian
optimisation in which the objective and constraints may be evaluated
independently. dcKG selects both the evaluation location and source by
estimating how each possible observation may improve the recommended
feasible solution, while retaining a coupled alternative to support
global exploration. Under finite and source-specific homoscedastic Gaussian
noise considered in
our analysis, the method is asymptotically consistent.

Across the benchmarks,
dcKG generally achieved the best or competitive performance. Its
largest gains occurred on problems with redundant constraints and
heterogeneous evaluation costs, where it avoided spending budget on
sources that provided little additional information. Its source allocation also adapted to differences in observation noise. The practical benchmarks further showed that decoupling
can remain beneficial even when all constraints are relevant, since
different sources may require different levels of accuracy to localise
the optimal feasible solution.

Future work will consider partially coupled source subsets,
multi-objective and higher-dimensional settings, more general noise
models, and scalable approximations for problems with larger numbers of
sources.

\section*{Acknowledgements}
Juan Ungredda thanks ESTECO for allowing him to dedicate time for this research. Xietao Wang Lin, Max Butler and James Town gratefully acknowledge funding through the Engineering and Physical Sciences Research Council through the Mathematics of Systems II Centre for Doctoral Training at the University of Warwick (reference EP/S022244/1). Computing facilities were provided by the Scientific Computing Research Technology Platform of the University of Warwick.

\bibliography{references_aaai,AR_refs}

@article{morita2022applying,
  title={Applying {Bayesian} optimization with {Gaussian} process regression to computational fluid dynamics problems},
  author={Morita, Yuki and Rezaeiravesh, Saleh and Tabatabaei, Narges and Vinuesa, Ricardo and Fukagata, Koji and Schlatter, Philipp},
  journal={Journal of Computational Physics},
  volume={449},
  pages={110788},
  year={2022},
  publisher={Elsevier}
}

@article{shahriari2015taking,
  title={Taking the human out of the loop: A review of {Bayesian} optimization},
  author={Shahriari, Bobak and Swersky, Kevin and Wang, Ziyu and Adams, Ryan P and De Freitas, Nando},
  journal={Proceedings of the IEEE},
  volume={104},
  number={1},
  pages={148--175},
  year={2015},
  publisher={IEEE}
}

@article{de2021greed,
  title={{Greed is good: Exploration and exploitation trade-offs in Bayesian optimisation}},
  author={De Ath, George and Everson, Richard M and Rahat, Alma AM and Fieldsend, Jonathan E},
  journal={ACM Transactions on Evolutionary Learning and Optimization},
  volume={1},
  number={1},
  pages={1--22},
  year={2021},
  publisher={ACM New York, NY}
}

@article{mockus:ei,
  title   = {{The application of Bayesian methods for seeking the extremum}},
  author  = {Mo{\v{c}}kus, Jonas and Tie{\v{s}}is, Vytautas and {\v{Z}}ilinskas, Antanas},
  journal = {Towards Global Optimization},
  volume  = {2},
  number  = {1},
  pages   = {117--129},
  year    = {1978}
}

@inproceedings{Balandat2020BoTorch:Optimization_2,
    title = {{BoTorch: A Framework for Efficient Monte-Carlo Bayesian Optimization}},
    year = {2020},
    booktitle = {Advances in Neural Information Processing Systems},
    author = {Balandat, Maximilian and Karrer, Brian and Jiang, Daniel and Daulton, Samuel and Letham, Ben and Wilson, Andrew G and Bakshy, Eytan},
    pages = {21524--21538},
    volume = {33},
    publisher = {Curran Associates, Inc.},
    url = {https://proceedings.neurips.cc/paper_files/paper/2020/file/f5b1b89d98b7286673128a5fb112cb9a-Paper.pdf}
}

@article{amini2024constrained,
  title   = {Constrained {Bayesian} optimization: A review},
  author  = {Amini, Sasan and Vannieuwenhuyse, Inneke and Morales-Hernandez, Alejandro},
  journal = {IEEE Access},
  year    = {2024},
  pages   = {1581--1593},
  publisher = {IEEE}
}

@inproceedings{Gardner2014BayesianConstraints_2,
    title = {{Bayesian optimization with inequality constraints}},
    year = {2014},
    booktitle = {International Conference on Machine Learning},
    author = {Gardner, Jacob R and Kusner, Matt J and Xu, Zhixiang and Weinberger, Kilian Q and Cunningham, John P},
    pages = {II–937–II–945},
    publisher = {JMLR.org}
}

@article{Gelbart2014BayesianConstraints_2,
    title = {{Bayesian Optimization with Unknown Constraints}},
    year = {2014},
    author = {Gelbart, Michael A. and Snoek, Jasper and Adams, Ryan P.},
    journal = {http://arxiv.org/abs/1403.5607},
    arxivId = {1403.5607}
}

@inproceedings{Hernandez-Lobato2015PredictiveConstraints_2,
    title = {Predictive entropy search for {Bayesian} optimization with unknown constraints},
    year = {2015},
    pages = {1699--1707},
    booktitle = {International Conference on Machine Learning},
    author = {Hern{\'{a}}ndez-Lobato, José Miguel and Gelbart, Michael A and Hoffman, Matthew W and Adams, Ryan P and Ghahramani, Zoubin}
}

@article{Jones1998EfficientFunctions_2,
    title = {Efficient global optimization of expensive black-box functions},
    year = {1998},
    journal = {Journal of Global Optimization},
    author = {Jones, Donald R and Schonlau, Matthias and Welch, William J},
    number = {4},
    pages = {455--492},
    volume = {13},
    doi = {10.1023/A:1008306431147}
}

@article{Liu1989OnOptimization_2,
    title = {{On the limited memory BFGS method for large scale optimization}},
    year = {1989},
    journal = {Mathematical Programming},
    author = {Liu, Dong C and Nocedal, Jorge},
    number = {1},
    pages = {503--528},
    volume = {45},
    doi = {10.1007/BF01589116}
}

@inproceedings{Nguyen2024OptimisticConstraints_2,
    title = {{Optimistic Bayesian optimization with unknown constraints}},
    year = {2024},
    booktitle = {International Conference on Learning Representations},
    pages = {2797--2808},
    author = {Nguyen, Quoc Phong and Theng, Wan and Chew, Ruth and Song, Le and Kian, Bryan and Low, Hsiang and Jaillet, Patrick}
}

@phdthesis{Sasena2002FlexibilityApproximations_2,
    title = {{Flexibility and Efficiency Enhancements for Constrained Global Design Optimization with Kriging Approximations}},
    year = {2002},
    author = {Sasena, Michael James},
    school={University of Michigan}
}

@incollection{Schonlau1998GlobalModels_2,
    title = {{Global versus local search in constrained optimization of computer models}},
    year = {1998},
    booktitle = {Lect Notes Monogr Ser},
    author = {Schonlau, Matthias and Welch, William and Jones, Donald},
    month = {1},
    pages = {11--25},
    volume = {34},
    publisher = {Institute of Mathematical Statistics},
    doi = {10.1214/lnms/1215456182}
}

@article{Scott2011TheRegression_2,
    title = {{The correlated knowledge gradient for simulation optimization of continuous parameters using Gaussian process regression}},
    year = {2011},
    journal = {SIAM Journal on Optimization},
    author = {Scott, Warren and Frazier, Peter and Powell, Warren},
    number = {3},
    pages = {996--1026},
    volume = {21},
    doi = {10.1137/100801275}
}

@article{Ungredda2024BayesianProblems_2,
    title = {{Bayesian optimisation for constrained problems}},
    year = {2024},
    journal = {ACM Transactions on Modeling and Computer Simulation},
    author = {Ungredda, Juan and Branke, Juergen},
    number = {2},
    month = {1},
    pages = {1--26},
    volume = {34},
    publisher = {Association for Computing Machinery (ACM)},
    doi = {10.1145/3641544},
    arxivId = {2105.13245}
}

@article{Ungredda2022EfficientOptimization_2,
    title = {{Efficient computation of the knowledge gradient for Bayesian optimization}},
    year = {2022},
    author = {Ungredda, Juan and Pearce, Michael and Branke, Juergen},
    journal={https://arxiv.org/abs/2209.15367}
}

@article{Letham2019ConstrainedExperiments_2,
    title = {{Constrained Bayesian optimization with noisy experiments}},
    year = {2019},
    journal = {Bayesian Analysis},
    author = {Letham, Benjamin and Karrer, Brian and Ottoni, Guilherme and Bakshy, Eytan},
    number = {2},
    pages = {495--519},
    volume = {14},
    publisher = {International Society for Bayesian Analysis},
    doi = {10.1214/18-BA1110},
    arxivId = {1706.07094}
}

@inproceedings{suzuki2020icml-multiobjective,
  title     = {{Multi-Objective Bayesian Optimization Using Pareto-Frontier Entropy}},
  author    = {Suzuki, Shinya and Takeno, Shion and Tamura, Tomoyuki and Shitara, Kazuki and Karasuyama, Masayuki},
  booktitle = {International Conference on Machine Learning},
  year      = {2020},
  pages     = {9279-9288},
  volume    = {119},
  url       = {https://mlanthology.org/icml/2020/suzuki2020icml-multiobjective/}
}

@inproceedings{li2021iclr-hwnasbench,
  title     = {{HW-NAS-Bench: Hardware-Aware Neural Architecture Search Benchmark}},
  author    = {Li, Chaojian and Yu, Zhongzhi and Fu, Yonggan and Zhang, Yongan and Zhao, Yang and You, Haoran and Yu, Qixuan and Wang, Yue and Hao, Cong and Lin, Yingyan},
  booktitle = {International Conference on Learning Representations},
  year      = {2021},
  url       = {https://mlanthology.org/iclr/2021/li2021iclr-hwnasbench/}
}

@article{iqbal2023flexibo,
  title={Flexibo: A decoupled cost-aware multi-objective optimization approach for deep neural networks},
  author={Iqbal, Md Shahriar and Su, Jianhai and Kotthoff, Lars and Jamshidi, Pooyan},
  journal={Journal of Artificial Intelligence Research},
  volume={77},
  pages={645--682},
  year={2023}
}

@article{long2025surrogate,
  title={Surrogate-based automated hyperparameter optimization for expensive automotive crashworthiness optimization: FX Long et al.},
  author={Long, Fu Xing and van Stein, Niki and Frenzel, Moritz and Krause, Peter and Gitterle, Markus and B{\"a}ck, Thomas},
  journal={Structural and Multidisciplinary Optimization},
  volume={68},
  number={4},
  pages={68},
  year={2025},
  publisher={Springer}
}

@article{Chew2026BOLT,
  title   = {{BoLT}: A Benchmark to Democratize Black-box Optimization Research for Expensive LLM Tasks},
  author  = {Chew, Ruth Wan Theng and Chen, Zhiliang and Hemachandra, Apivich and Low, Bryan Kian Hsiang},
  journal = {arXiv preprint arXiv:2605.17000},
  year    = {2026},
  doi     = {10.48550/arXiv.2605.17000}
}

@inproceedings{Balandat2020BoTorch:Optimization,
    title = {{BoTorch: A Framework for Efficient Monte-Carlo Bayesian Optimization}},
    year = {2020},
    booktitle = {Advances in Neural Information Processing Systems},
    author = {Balandat, Maximilian and Karrer, Brian and Jiang, Daniel and Daulton, Samuel and Letham, Ben and Wilson, Andrew G and Bakshy, Eytan},
    editor = {Larochelle, H and Ranzato, M and Hadsell, R and Balcan, M F and Lin, H},
    pages = {21524--21538},
    volume = {33},
    publisher = {Curran Associates, Inc.},
    url = {https://proceedings.neurips.cc/paper_files/paper/2020/file/f5b1b89d98b7286673128a5fb112cb9a-Paper.pdf}
}

@inproceedings{Nguyen2024OptimisticConstraints,
    title = {{Optimistic Bayesian Optimization with Unknown Constraints}},
    year = {2024},
    booktitle = {The Twelfth International Conference on Learning Representations},
    author = {Nguyen, Quoc Phong and Theng, Wan and Chew, Ruth and Song, Le and Kian, Bryan and Low, Hsiang and Jaillet, Patrick}
}

@article{frazier2009knowledge,
  title={The knowledge-gradient policy for correlated normal beliefs},
  author={Frazier, Peter and Powell, Warren and Dayanik, Savas},
  journal={INFORMS journal on Computing},
  volume={21},
  number={4},
  pages={599--613},
  year={2009},
  publisher={INFORMS}
}

@inproceedings{buckingham2025knowledge,
  title={Knowledge gradient for multi-objective Bayesian optimization with decoupled evaluations},
  author={Buckingham, Jack and Rojas-Gonzalez, Sebastian and Branke, Juergen},
  booktitle={International Conference on Evolutionary Multi-Criterion Optimization},
  pages={117--132},
  year={2025},
  organization={Springer}
}

\clearpage

\appendix

\section{Implementation and Parameter Details}
\label{Appendix:Parameters_details}

\paragraph{Optimisation settings.}
Except for PESC, UCB-C, and UCB-D, all methods were implemented in
BoTorch~\cite{Balandat2020BoTorch:Optimization_2}. The recommended
solution under the current posterior was obtained using
\texttt{optimize\_acqf} with 20 restarts and 2048 raw samples.
Acquisition functions were optimised using 15 restarts and 72 raw
samples, with the current posterior-mean maximiser included as an
additional initial condition. These optimisations used the L-BFGS-B
algorithm~\cite{Liu1989OnOptimization_2} through SciPy.

\paragraph{Knowledge-Gradient approximations.}
For objective-source dcKG, the expectation over the objective
observation is evaluated exactly on the optimised discretisation using
the discrete Knowledge Gradient operator. For constraint-source dcKG,
the one-dimensional expectation is approximated using
$n_y=7$ deterministic Gaussian quantiles.

For cKG, we use $n_c=5$ Sobol quasi-random vectors in
$\mathbb{R}^{K}$ to represent joint constraint realisations. Conditional
on each realisation, the expectation over the objective observation is
evaluated exactly using the discrete Knowledge Gradient operator.
Consequently, cKG requires five conditional discrete-KG evaluations,
rather than a Cartesian product of objective and constraint fantasies.

For both dcKG and cKG, the candidate sampling location and the
$n_d$ discretisation points are jointly optimised using multi-start
L-BFGS. The discretisation is initialised from maximisers of
Thompson-style fantasised performance landscapes. Unless otherwise
specified, we use $n_d=7$ discretisation points. For the cKG constraint selection, $\delta$ is set to $10^{-7}$ in all experiments.

\paragraph{Surrogate models.}
The objective and constraints are modelled independently using
Gaussian processes with Matérn-$5/2$ kernels. Kernel hyperparameters
and source-specific likelihood noise are estimated by maximising the
marginal likelihood using L-BFGS-B. For deterministic benchmarks, a
small numerical noise floor is used where required for stability.

\paragraph{Baseline implementations.}
cKG was based on the implementation accompanying
\citet{Ungredda2024BayesianProblems_2}, while cEI was implemented in
BoTorch. PESC was evaluated using its original Spearmint
implementation~\cite{Hernandez-Lobato2015PredictiveConstraints_2}.
Because this implementation does not readily support an identical
initial experimental design, its initialisation follows the original
Spearmint procedure.

UCB-C and UCB-D were adapted from the implementation accompanying
\citet{Nguyen2024OptimisticConstraints_2}. For deterministic problems,
their assumed observation noise was set to a small fixed value to
prevent the models from estimating spurious noise. Their original
$100\times100$ candidate grid was replaced by a
$1000\times1000$ grid to reduce errors arising from discretisation.
For noisy experiments, the likelihood-noise parameters were estimated
jointly with the remaining GP hyperparameters by maximising the
marginal likelihood.

PESC was evaluated using its original Spearmint
implementation~\cite{Hernandez-Lobato2015PredictiveConstraints_2}.
As also noted by \citet{Nguyen2024OptimisticConstraints_2}, this
implementation does not readily permit an identical initial
experimental design, and its initialisation therefore follows the
original Spearmint procedure. In our experiments, the implementation
also proved unstable on longer runs, with some executions terminating
before the available budget was exhausted. Such runs were restarted
from the iteration at which they had failed and continued in this way
until the full budget was used, so that every reported PESC run covers
the same budget as the other methods. Extending it to the machine-learning benchmarks would additionally have
required substantial modifications to support their software
dependencies and evaluation interfaces. We therefore report PESC only
on the standard synthetic benchmarks for which the original
implementation completed reliably, rather than evaluating a modified
implementation that might no longer faithfully represent the published
method.

\subsection{Initial Designs}
\label{app:initial_designs}

Every method starts from an initial design that is evaluated before
sequential acquisition begins.

For dcKG, cKG, and cEI, every source is initialised with $n_0$
evaluations at points drawn from Latin hypercube designs generated with
the seed of the run, so the three methods start from the same initial
data in runs with the same seed. We use $n_0=6$ for Mystery,
constrained Branin, Test Function~2, Pressure Vessel, and Speed
Reducer, and $n_0=30$ for the CNN and DMO benchmarks. These initial
evaluations are not counted towards the budget $B$. 

UCB-C and UCB-D draw their initial points uniformly at random from the
finite candidate set of their implementation, using the index of the
run as the seed. The number of initial points is specified separately
for each source in this implementation. Each source receives
6 initial points on Mystery, constrained Branin, Test
Function~2, Pressure Vessel, and Speed Reducer and $30$ initial points on the CNN and DMO benchmarks. As for the other methods, the initial evaluations are
not counted towards the budget.

PESC follows the default initialisation of Spearmint. A single
point from a fixed Sobol sequence is evaluated before the PESC
acquisition function is used.

\section{dcKG Optimisation Procedure}
\label{app:dckg_algorithm}

At each iteration, the objective and constraint surrogate models are
fitted to their respective datasets. The $K+1$ source-specific dcKG
acquisition functions are then optimised independently. In parallel, a
coupled cKG proposal is obtained by jointly considering the objective
and all constraints.

For the coupled proposal, constraints whose predicted probability of
feasibility exceeds $1-\delta$ at the selected location may be omitted
from the evaluation. So that value and cost describe the same action,
two coupled alternatives are considered: evaluating all sources, with
the cKG value normalised by the total cost of all sources; and
evaluating only the objective and the retained constraints, with the
cKG value computed keeping the omitted constraints fixed and normalised
by the cost of the retained sources. The algorithm then
selects the individual or coupled alternative with the largest
cost-normalised acquisition value.

\begin{algorithm}[t]
\caption{Decoupled Constrained Knowledge Gradient (dcKG)}
\label{alg:dckg}
\begin{algorithmic}[1]

\STATE Fit the GP models using
$\{D_k^t\}_{k=0}^{K}$

\FOR{$k=0,\dots,K$}
    \STATE $(x_k^\star,\widetilde{a}_k^\star)
    \leftarrow
    \textsc{Optimise}(\mathrm{dcKG}_t^{k})$
    \COMMENT{unnormalised}
    
    \STATE $a_k^\star
    \leftarrow
    \widetilde{a}_k^\star/b_k$
\ENDFOR

\STATE $(x_{\mathrm{c}}^\star,\widetilde{a}_{\mathrm{c}}^\star)
\leftarrow
\textsc{Optimise}(\mathrm{cKG}_t)$
\COMMENT{unnormalised}

\STATE $\mathcal{K}(x_{\mathrm{c}}^\star)
\leftarrow
\{k\in\{1,\dots,K\}:
\mathrm{PF}_k^t(x_{\mathrm{c}}^\star)<1-\delta\}$

\STATE $S_{t+1}^{c}
\leftarrow
\{0\}\cup\mathcal{K}(x_{\mathrm{c}}^\star)$

\STATE $\widetilde{a}_{S}^\star
\leftarrow
\mathrm{cKG}_t(x_{\mathrm{c}}^\star)$ with constraints
$k\notin S_{t+1}^{c}$ kept fixed

\STATE $a_{S}^\star
\leftarrow
\widetilde{a}_{S}^\star
\big/
\sum_{k\in S_{t+1}^{c}}b_k$,
\quad
$a_{\mathrm{all}}^\star
\leftarrow
\widetilde{a}_{\mathrm{c}}^\star
\big/
\sum_{k=0}^{K}b_k$

\IF{$\max(a_{S}^\star,a_{\mathrm{all}}^\star)>
\max_{k=0,\dots,K}a_k^\star$}

    \STATE $S_{t+1}
    \leftarrow
    S_{t+1}^{c}$ if $a_{S}^\star\ge a_{\mathrm{all}}^\star$,
    else $\{0,\dots,K\}$

    \STATE Evaluate the sources in $S_{t+1}$ at $x_{\mathrm{c}}^\star$

    \STATE Update
    $\{D_k^t\}_{k\in S_{t+1}}$
    to
    $\{D_k^{t+1}\}_{k\in S_{t+1}}$

\ELSE

    \STATE $k^\star
    \leftarrow
    \arg\max_{k=0,\dots,K}a_k^\star$

    \STATE $S_{t+1}\leftarrow\{k^\star\}$

    \STATE Evaluate source $k^\star$ at $x_{k^\star}^\star$

    \STATE Update $D_{k^\star}^t$ to $D_{k^\star}^{t+1}$

\ENDIF

\end{algorithmic}
\end{algorithm}

\subsection{Computational Complexity}
\label{app:computational_complexity}

We analyse the computational complexity of evaluating and optimising the
proposed acquisition functions, including the GP posterior computations
required during the optimisation of the acquisition function. Let $K$ denote the
number of constraints, $n_d$ the number of points in the discretisation
$\mathcal{X}_d$, $n_y$ the number of Gaussian quadrature points used for
a constraint-source dcKG evaluation, and $n_c$ the number of Sobol
samples used to approximate the outer constraint expectation in cKG.
Let $n_k$ denote the number of observations available for source $k$,
where $k=0$ denotes the objective and $k=1,\ldots,K$ the constraints.

We assume exact GP models and that the factorisation of each training
covariance matrix has already been computed when fitting the surrogate.
GP model fitting is therefore excluded from the acquisition-function
complexities below.

\paragraph{GP posterior evaluation.}
During acquisition-function optimisation, posterior quantities must be
recomputed whenever the candidate location or the jointly optimised
discretisation changes. Let $N_{test}=\mathcal{O}(n_d)$ denote the number of
prediction locations involved in one acquisition-function evaluation,
including the candidate, current recommendation, and discretisation
points.

For source $k$, given a cached factorisation of its
$n_k\times n_k$ training covariance matrix, evaluating the posterior
mean at $N_{test}$ locations requires
\[
P_{\mu}(n_k,N_{test})
=
\mathcal{O}(n_kM).
\]
Computing the posterior mean and marginal variances requires solving the
corresponding triangular system for the $N_{test}$ test-location covariance
vectors, giving
\[
P_{\mathrm{mv}}(n_k,N_{test})
=
\mathcal{O}(n_k^2M)
\]
for a standard dense exact GP.

The dcKG reparameterisation additionally requires the posterior
cross-covariance between the candidate evaluation location and the
points at which the fantasised landscape is evaluated. Importantly,
only this covariance vector is required rather than the complete
$N_{test}\times N_{test}$ joint posterior covariance matrix. Given the cached
training factorisation, this vector can be computed with complexity
\[
P_{\mathrm{cross}}(n_k,N_{test})
=
\mathcal{O}(n_k^2+n_kM).
\]
However, whenever marginal posterior variances are already required,
computing the additional candidate-to-discretisation covariance does
not change the dominant posterior complexity of computing the marginal variance.

The complete
$N_{test}\times N_{test}$ covariance matrix is not required by the dcKG formulation,
which only uses the covariance between the candidate evaluation and the
points of the discretisation. The analysis below therefore considers
the posterior quantities required by the formulation.

The gradients required by multi-start L-BFGS optimisation are obtained
through automatic differentiation. Reverse-mode differentiation
introduces additional computational and memory overhead but does not
change the asymptotic orders considered below.

\paragraph{Discrete Knowledge Gradient.}
The discrete Knowledge Gradient operator evaluates
\[
\mathbb{E}_{Z}
\left[
\max_{i=1,\ldots,n_d}
\left\{
\alpha_i+\beta_i Z
\right\}
\right]
\]
by first sorting the $n_d$ affine functions according to their slopes
and then constructing their upper envelope. The sorting step has
complexity $\mathcal{O}(n_d\log n_d)$, while the subsequent envelope
construction is linear in $n_d$. Consequently, one discrete Knowledge
Gradient evaluation has complexity
\[
\mathcal{O}(n_d\log n_d).
\]

\paragraph{Objective-source dcKG.}
For $\mathrm{dcKG}^{0}$, the objective posterior mean and the
candidate-to-discretisation posterior covariance are required to
construct the reparameterised objective landscape. Since evaluating
the objective leaves all constraint posteriors unchanged, computing the
probability of feasibility additionally requires the posterior means
and marginal variances of the $K$ constraint models.

One evaluation of the objective-source acquisition function therefore
has complexity
\begin{align}
C_{\mathrm{dcKG}^{0}}
=
&\;
P_{\mu}(n_0,N_{test})
+
P_{\mathrm{cross}}(n_0,N_{test})
+
\sum_{j=1}^{K}
P_{\mathrm{mv}}(n_j,N_{test})
\nonumber\\
&+
\mathcal{O}
\left(
n_d(K+\log n_d)
\right).
\label{eq:dckg0_complexity_full}
\end{align}
The final term accounts for constructing the probability of feasibility
over the discretisation and evaluating the discrete Knowledge Gradient
operator. Substituting the GP posterior complexities gives
\begin{equation}
C_{\mathrm{dcKG}^{0}}
=
\mathcal{O}
\left(
n_0^2+n_0M
+
N_{test}\sum_{j=1}^{K}n_j^2
+
n_d(K+\log n_d)
\right).
\label{eq:dckg0_complexity_expanded}
\end{equation}
Since $N_{test}=\mathcal{O}(n_d)$, the total complexity of one
objective-source dcKG evaluation is therefore
\begin{equation}
C_{\mathrm{dcKG}^{0}}
=
\mathcal{O}
\left(
n_0^2
+
n_0n_d
+
n_d\sum_{j=1}^{K}n_j^2
+
n_d(K+\log n_d)
\right).
\label{eq:dckg0_complexity_final}
\end{equation}

\paragraph{Constraint-source dcKG.}
When constraint $k$ is selected, its posterior mean, marginal variance,
and candidate-to-discretisation covariance are required to construct
the fantasised constraint posterior. Since evaluating a constraint
leaves the objective posterior unchanged,
$\mu_f^{t+1}=\mu_f^t$, only the posterior mean of the objective is
required. The remaining constraints require posterior means and
marginal variances to construct the probability of feasibility.

These posterior quantities are computed once per acquisition-function
evaluation and reused across all $n_y$ quadrature realisations. Hence,
for $k=1,\ldots,K$,
\begin{align}
C_{\mathrm{dcKG}^{k}}
=
&\;
P_{\mu}(n_0,N_{test})
+
P_{\mathrm{mv}}(n_k,N_{test})
+
P_{\mathrm{cross}}(n_k,N_{test})
\nonumber\\
&+
\sum_{\substack{j=1\\j\neq k}}^{K}
P_{\mathrm{mv}}(n_j,N_{test})
+
\mathcal{O}
\left(
n_d(K+n_y)
\right).
\label{eq:dckgk_complexity_full}
\end{align}

Since the marginal-variance computation for the selected constraint
already has complexity $\mathcal{O}(n_k^2M)$, its additional
candidate-to-discretisation covariance does not alter the leading
order. Therefore,
\begin{equation}
C_{\mathrm{dcKG}^{k}}
=
\mathcal{O}
\left(
n_0M
+
N_{test}\sum_{j=1}^{K}n_j^2
+
n_d(K+n_y)
\right)
\label{eq:dckgk_complexity_expanded}
\end{equation}

Importantly, the GP posterior computations do not scale with $n_y$.
The $n_y$ fantasised posterior means are generated from a single set of
posterior quantities through the reparameterisation in
Eq.~\ref{eq:reparam}. The dependence on $n_y$ therefore arises only
from constructing and maximising the resulting fantasised performance
landscapes.

Since $N_{test}=\mathcal{O}(n_d)$, the total complexity of one
constraint-source dcKG evaluation is
\begin{equation}
C_{\mathrm{dcKG}^{k}}
=
\mathcal{O}
\left(
n_0n_d
+
n_d\sum_{j=1}^{K}n_j^2
+
n_d(K+n_y)
\right).
\label{eq:dckgk_complexity_final}
\end{equation}

\paragraph{Coupled cKG.}
For cKG, the objective and all $K$ constraint models are updated
jointly. The objective requires its posterior mean and
candidate-to-discretisation covariance, while each constraint requires
its posterior mean, marginal variance, and
candidate-to-discretisation covariance.

These posterior quantities are computed once per cKG acquisition
evaluation and reused across all $n_c$ Sobol constraint realisations.
Consequently,
\begin{align}
C_{\mathrm{cKG}}
=
&\;
P_{\mu}(n_0,N_{test})
+
P_{\mathrm{cross}}(n_0,N_{test})
\nonumber\\
&+
\sum_{j=1}^{K}
\left[
P_{\mathrm{mv}}(n_j,N_{test})
+
P_{\mathrm{cross}}(n_j,N_{test})
\right]
\nonumber\\
&+
\mathcal{O}
\left(
n_cn_d
\left(
K+\log n_d
\right)
\right).
\label{eq:ckg_complexity}
\end{align}

Since the candidate-to-discretisation covariance of each constraint is
lower order than its marginal-variance computation, this simplifies to
\begin{equation}
C_{\mathrm{cKG}}
=
\mathcal{O}
\left(
n_0^2+n_0M
+
N_{test}\sum_{j=1}^{K}n_j^2
+
n_cn_d(K+\log n_d)
\right).
\label{eq:ckg_complexity_expanded}
\end{equation}

The GP posterior quantities are computed once and reused across all
$n_c$ joint constraint realisations. The dependence on $n_c$ therefore
arises from propagating these realisations across the discretisation
and evaluating one discrete Knowledge Gradient for each realisation.

Since $N_{test}=\mathcal{O}(n_d)$, the total complexity of one cKG evaluation
is therefore
\begin{equation}
C_{\mathrm{cKG}}
=
\mathcal{O}
\left(
n_0^2
+
n_0n_d
+
n_d\sum_{j=1}^{K}n_j^2
+
n_cn_d(K+\log n_d)
\right).
\label{eq:ckg_complexity_final}
\end{equation}

\paragraph{Acquisition-function optimisation.}
The preceding expressions describe a single evaluation of each
acquisition function. In practice, the candidate location
$x_{t+1}$ and the discretisation $\mathcal{X}_d$ are jointly optimised
using multi-start L-BFGS. Consequently, the required GP posterior
quantities must be recomputed whenever these optimisation variables
change.

Let $N_0$ denote the total number of acquisition-function evaluations
required to optimise $\mathrm{dcKG}^{0}$, $N_k$ the corresponding
number required for $\mathrm{dcKG}^{k}$, and $N_{\mathrm{c}}$ the
number required for cKG. The total sequential computational cost of
one source-selection step is therefore
\begin{equation}
\begin{aligned}
T_{\mathrm{seq}}
=
\mathcal{O}\Big(
&
N_0 C_{\mathrm{dcKG}^{0}}
+
\sum_{k=1}^{K}
N_k C_{\mathrm{dcKG}^{k}}
\\
&+
(N_{\mathrm{c}}+1)C_{\mathrm{cKG}}
\Big).
\end{aligned}
\label{eq:total_optimisation_complexity}
\end{equation}

The additional $C_{\mathrm{cKG}}$ term accounts for the single
evaluation of cKG at $x_{\mathrm{c}}^\star$ with the constraints
$k\notin S_{t+1}^{c}$ kept fixed (Algorithm~\ref{alg:dckg}, line 9),
which reuses the optimised discretisation and has the same order as one
cKG evaluation. Computing $\mathcal{K}(\cdot)$ requires the probability
of feasibility at a single location, which is of lower order.

The total cost therefore depends not only on the cost of evaluating an
acquisition function once, but also on the number of evaluations
required by the numerical optimiser. This quantity may differ across
sources because their acquisition landscapes can differ substantially
in shape.

\paragraph{Parallel optimisation across sources.}
The $K+1$ source-specific acquisition functions
$\{\mathrm{dcKG}^{k}\}_{k=0}^{K}$ are conditionally independent given
the current surrogate models. Optimising $\mathrm{dcKG}^{k}$ does not
require candidate locations, intermediate iterates, or acquisition
values produced while optimising another source. Their multi-start
optimisation problems can therefore be executed concurrently using
independent workers.

The auxiliary cKG optimisation is also independent of the
source-specific dcKG optimisations and can be executed concurrently.
Since Algorithm~\ref{alg:dckg} evaluates cKG at every iteration, the
ideal wall-clock complexity of the complete source-selection step is
therefore
\begin{equation}
T_{\mathrm{par}}
=
\mathcal{O}
\left(
\max
\left\{
\max_{k=0,\ldots,K}
N_k C_{\mathrm{dcKG}^{k}},
\;
(N_{\mathrm{c}}+1)C_{\mathrm{cKG}}
\right\}
\right).
\end{equation}

The $K+1$ decoupled source optimisations are therefore embarrassingly
parallel. 

\section{Wall-Clock Time of Acquisition Optimisation}
\label{sec:wall_clock}

Although dcKG improves query efficiency, selecting the next evaluation
requires more computation than simpler acquisition strategies. For the
expensive real-world problems targeted by BO, however, this overhead is
typically small relative to the time required to evaluate the objective
or constraints. In this regime, spending additional computational effort
to select more informative evaluations is justified by the resulting
reduction in expensive function queries.

We assess this overhead on a two-dimensional test problem whose objective
and $K\in\{1,3,8\}$ constraints are fixed sample paths drawn from a GP
prior, with approximately $20\%$ of the domain feasible. Each GP contains
$n_{\mathrm{train}}\in\{21,81,156\}$ observations, corresponding to
$10\%$, $50\%$, and $100\%$ of a budget of $150$ evaluations after $6$
initial points. Experiments were conducted in double precision on a
Lenovo laptop running Ubuntu~24.04 LTS, equipped with an AMD Ryzen~AI~7
PRO~350 processor and 54~GiB of memory. To ensure reproducible
measurements all numerical
thread pools were restricted to a single thread. The default acquisition
and optimisation settings used in the remaining experiments were
retained, including $n_d=64$ for dcKG and cKG. PESC and UCB-D were timed
with the implementations described in Section~\ref{Appendix:Parameters_details} on exactly the same
datasets.

Table~\ref{tab:wall_clock} reports two types of wall-clock measurements,
both in seconds. The top table gives the time required to optimise each
acquisition independently: objective-source dcKG (dcKG-$f$),
constraint-source dcKG (dcKG-$c$, averaged over the $K$ constraints), the coupled cKG alternative, and cEI.
These measurements include restart initialisation and the complete
multi-start L-BFGS-B optimisation, but exclude GP fitting. The bottom
table reports directly measured sequential BO iterations. A dcKG
iteration includes refitting both GPs from scratch, computing the current
recommendation, constructing and sequentially optimising dcKG-$f$, the
$K$
dcKG-$c$ acquisitions, and cKG, selecting the cost-normalised alternative, evaluating
the selected source or sources, and updating the corresponding datasets.

The cKG and cEI iterations include the model-fitting and
recommendation steps, followed by the optimisation of their single
acquisition, coupled source evaluation, and dataset updates. The PESC and
UCB-D iterations include model fitting and the optimisation of their
acquisitions for all sources.

All values are averaged over the three training sizes and reported as
the mean $\pm$ one sample standard deviation over three timed
repetitions with different initial datasets. Each method was preceded by
one untimed warm-up.

\begin{table}[t]
\centering
\scriptsize
\setlength{\tabcolsep}{2.6pt}
\caption{Single-threaded CPU wall-clock times on a GP-sample problem with
$K$ constraints, averaged over $n_{\mathrm{train}}\in\{21,81,156\}$. The top table
excludes GP fitting, while the bottom table reports complete sequential
BO iterations.}
\label{tab:wall_clock}

\textbf{Acquisition optimisation [s]}

\vspace{0.25em}

\begin{tabular}{rcccc}
\toprule
$n_{\mathrm{train}}$
& dcKG-$f$
& dcKG-$c$
& cKG
& cEI \\
\midrule
\midrule
1
& $1.16 \pm 0.24$
& $0.408 \pm 0.313$
& $1.58 \pm 0.28$
& $0.195 \pm 0.072$ \\
3
& $1.11 \pm 0.42$
& $0.532 \pm 0.132$
& $2.44 \pm 0.70$
& $0.398 \pm 0.012$ \\
8
& $1.96 \pm 0.14$
& $0.779 \pm 0.212$
& $3.99 \pm 1.04$
& $0.825 \pm 0.117$ \\
\bottomrule
\end{tabular}

\vspace{0.7em}

\textbf{Sequential BO iteration [s]}

\vspace{0.25em}

\begin{tabular}{rccccc}
\toprule
$K$
& dcKG
& cKG
& cEI
& PESC
& UCB-D \\
\midrule
1
& $3.74 \pm 0.41$
& $1.99 \pm 0.11$
& $0.807 \pm 0.136$
& $5.55 \pm 0.05$
& $3.15 \pm 0.003$ \\
3
& $6.03 \pm 1.10$
& $3.21 \pm 0.63$
& $1.27 \pm 0.20$
& $10.47 \pm 0.95$
& $6.26 \pm 0.01$ \\
8
& $14.20 \pm 1.98$
& $6.19 \pm 0.80$
& $2.93 \pm 0.35$
& $22.62 \pm 0.71$
& $14.13 \pm 0.04$ \\
\bottomrule
\end{tabular}
\end{table}

As expected, the dcKG and cKG acquisitions are more expensive to
optimise than cEI. This additional cost arises because a sequential
dcKG iteration optimises $K+2$ separate acquisition functions, including
their adaptive discretisations. Nevertheless, the complete overhead
remains approximately $4$--$14$ seconds for the tested settings. PESC is
the most expensive method for every $K$, while UCB-D requires a time
comparable to dcKG.Since the test problem can be evaluated almost instantaneously, these measurements
mainly represent the BO overhead; for the intended applications,
individual source evaluations may require minutes or hours.

The acquisition-optimisation times should be interpreted as empirical
runtime measurements rather than as a controlled asymptotic scaling
study. Their duration depends not only on the number of GP observations,
but also on the number of function, gradient, and line-search evaluations
required by L-BFGS-B for the resulting acquisition landscape. Finally,
the reported dcKG iteration is deliberately sequential: the
source-specific and coupled acquisitions can be optimised independently,
so concurrent execution could further reduce the wall-clock overhead.

\section{Additional Results}
\subsection{Ablation Results}
\label{app:ablation_details}

\begin{figure}[t]
    \centering
    \includegraphics[width=\linewidth]{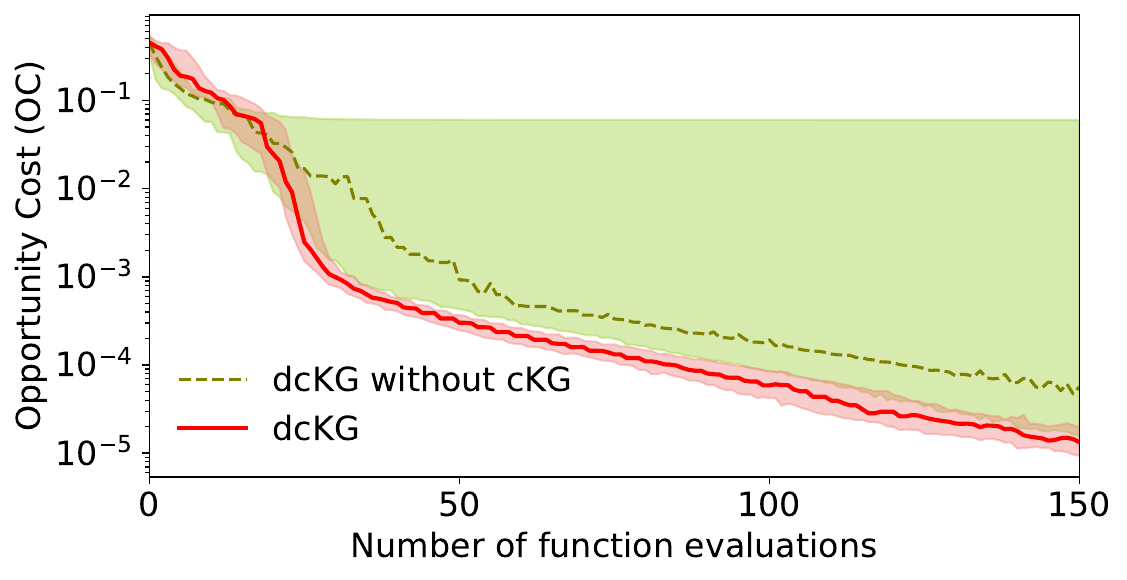}
    \caption{Test Function~2 comparing dcKG with a
    variant that excludes the coupled cKG alternative.}
    \label{fig:ablation}
\end{figure}

We assess the role of the coupled cKG alternative by comparing dcKG
with a variant restricted to source-specific acquisitions on Test
Function~2. This problem contains three constraints, of which $c_2$ is
inactive at the optimum. Figure~\ref{fig:ablation} shows that, although
the two variants make similar initial progress, removing cKG leads to
slower convergence, a higher median opportunity cost, and a
substantially wider interquartile range across the 40 runs. In
particular, the nearly constant upper interquartile bound indicates
that a subset of runs stagnates at approximately the same relatively
high opportunity-cost value. The coupled alternative therefore
improves both the performance and reliability of dcKG by allowing
objective and constraint uncertainty to be reduced jointly when no
individual source provides sufficient value of information.

\subsection{Sensitivity to $\delta$}
\label{app:delta_sensitivity}

The threshold $\delta$ determines which constraints are included in the
coupled evaluation. A constraint is omitted when its probability of
feasibility at the coupled location exceeds $1-\delta$. The default value $\delta=10^{-7}$ is deliberately conservative. A
constraint is only omitted when the surrogate is practically certain that
it is satisfied, and the cost saved by omitting it is therefore unlikely
to come at the expense of information about the feasible region.

We assess the sensitivity of dcKG to this choice on Mystery, Pressure
Vessel, and the modified BOLT data-mixture benchmark (DMO). For each
problem, dcKG was run with $\delta\in\{10^{-12},10^{-7},10^{-3}\}$. All other settings are identical to those of the main
experiments. Mystery and Pressure Vessel start from $6$ initial points
and use a total budget of $160$ evaluations; DMO starts from $30$ initial
points and uses a total budget of $300$ evaluations, and all sources have
equal cost. The opportunity cost of the final recommendation is shown in Table~\ref{tab:delta_sensitivity}.

\begin{table}[t]
\centering
\scriptsize
\setlength{\tabcolsep}{2.6pt}
\caption{Final opportunity cost of dcKG for different values of the
threshold $\delta$. Every entry reports the median and, in brackets, the
interquartile range $[q_{25},q_{75}]$ over ten runs. The default value
is $\delta=10^{-7}$.}
\label{tab:delta_sensitivity}
\begin{tabular}{lccc}
\toprule
Problem
& $\delta=10^{-12}$
& $\delta=10^{-7}$
& $\delta=10^{-3}$ \\
\midrule
Mystery ($\times10^{-4}$)
& 3.55 [3.02, 5.59] & 4.03 [3.14, 4.96] & 13.9 [13.1, 14.3] \\
Pressure Vessel
& 2810 [993, 9810] & 1690 [1170, 2500] & 8710 [1310, 17400] \\
DMO ($\times10^{-2}$)
& 2.68 [2.67, 2.69] & 2.69 [2.68, 2.70] & 2.69 [2.68, 2.69] \\
\bottomrule
\end{tabular}
\end{table}

The results support the conservative choice of $\delta$. On DMO, the
final opportunity cost ranges overlap almost entirely. The threshold therefore
has no measurable effect on this problem.

On Mystery, reducing $\delta$ from $10^{-7}$ to $10^{-12}$ has no
noticeable effect, as both the medians and the interquartile ranges
agree closely. Increasing $\delta$ to $10^{-3}$ raises the median
opportunity cost by a factor of about 3.5. The interquartile range at
this value is narrow and lies entirely above the other two. 

On Pressure Vessel, the variability between runs is larger than on the
other problems, and the default value gives both the lowest median and
the narrowest interquartile range. Decreasing $\delta$ to $10^{-12}$
raises the median and widens the upper quartile, although the default
median lies inside the interquartile range obtained with $10^{-12}$.
Increasing $\delta$ to $10^{-3}$ has a stronger effect, as two of the ten runs end without a feasible recommendation. This
illustrates the main risk of a large threshold, which is to stop
evaluating constraints whose feasibility is not yet well found.

Overall, the performance of dcKG does not depend strongly on $\delta$ as
long as $\delta$ is small. Values several orders of magnitude below the
default give comparable results, whereas a large threshold can degrade
the final recommendation. The default value $\delta=10^{-7}$ lies well
within the range where the method is insensitive to the choice.

\subsection{Sensitivity to $n_d$, $n_y$, and $n_c$}
\label{app:param_sensitivity}

We vary the discretisation size $n_d\in\{16,64,128\}$, the number of
Gaussian quantiles $n_y\in\{3,7,9\}$ for constraint-source dcKG, and the
number of Sobol vectors $n_c\in\{3,5,7\}$ for cKG, one at a time around
the defaults $n_d=64$, $n_y=7$, and $n_c=5$. Problems, budgets, initial designs, and the statistical
test are those of Section~\ref{app:delta_sensitivity}. Each non-default
setting is currently based on eight runs, and the default on the forty
runs of the main experiments.

\begin{table}[t]
\centering
\scriptsize
\setlength{\tabcolsep}{4pt}
\caption{Final opportunity cost of dcKG when one of $n_d$, $n_y$, or
$n_c$ is changed from its default, given as the median and interquartile
range $[q_{25},q_{75}]$. The default ($^{\ast}$, $n_d=64$, $n_y=7$,
$n_c=5$) is based on forty runs and every other setting currently on
six runs. The column $p$ gives the unadjusted $p$-value of a two-sided
Mann--Whitney U test against the default.}
\label{tab:param_sensitivity}
\begin{tabular}{lcc}
\toprule
Setting & Opportunity cost & $p$ \\
\midrule
\multicolumn{3}{l}{\textit{Mystery ($\times10^{-4}$)}} \\
Default$^{\ast}$ & 3.22 [2.74, 4.29] & -- \\
$n_d=16$ & 3.27 [3.13, 3.55] & 0.96 \\
$n_d=128$ & 3.17 [2.81, 3.79] & 0.81 \\
$n_y=3$ & 2.86 [2.70, 2.93] & 0.17 \\
$n_y=9$ & 2.99 [2.82, 3.56] & 0.62 \\
$n_c=3$ & 3.18 [2.80, 4.78] & 0.84 \\
$n_c=7$ & 3.40 [3.05, 4.84] & 0.71 \\
\midrule
\multicolumn{3}{l}{\textit{Pressure Vessel}} \\
Default$^{\ast}$ & 2560 [1160, 6590] & -- \\
$n_d=16$ & 3920 [913, 198000] & 0.68 \\
$n_d=128$ & 2240 [1030, 6730] & 0.66 \\
$n_y=3$ & 2360 [952, 4140] & 0.76 \\
$n_y=9$ & 2050 [517, 4070] & 0.48 \\
$n_c=3$ & 1530 [886, 2660] & 0.32 \\
$n_c=7$ & 5460 [4750, 6250] & 0.19 \\
\midrule
\multicolumn{3}{l}{\textit{DMO ($\times10^{-2}$)}} \\
Default$^{\ast}$ & 2.69 [2.68, 2.72] & -- \\
$n_d=16$ & 2.68 [2.67, 2.68] & 0.22 \\
$n_d=128$ & 2.68 [2.67, 2.68] & 0.047 \\
$n_y=3$ & 2.68 [2.68, 2.70] & 0.74 \\
$n_y=9$ & 2.69 [2.69, 2.69] & 0.69 \\
$n_c=3$ & 2.67 [2.67, 2.67] & 0.005 \\
$n_c=7$ & 2.68 [2.67, 2.69] & 0.24 \\
\bottomrule
\end{tabular}
\end{table}
% TODO (interim): update the quoted p-values when the sweep has finished.
None of the eighteen comparisons in Table~\ref{tab:param_sensitivity} is
significant, and the smallest adjusted
$p$-value is $0.10$. On Mystery and Pressure Vessel, all unadjusted
$p$-values are at least $0.17$, and on Pressure Vessel the differences
are dominated by the large variability between runs. On DMO, the
unadjusted $p$-values for $n_c=3$ ($p=0.005$) and $n_d=128$ ($p=0.047$)
are below $0.05$. In both cases the median is lower than the default by
less than one percent, which is small compared with the variability of
the default runs. In every case, the median of a setting differs from
the default median by less than the width of the default interquartile
range.

Over the tested ranges, the sampled runs therefore
provide no significant evidence, after correction for multiple
comparisons, that dcKG is sensitive to $n_d$, $n_y$, or $n_c$, and the
two unadjusted difference corresponds to a change of less than one
percent in the median.

\subsection{Geometric Effect of Noise on Constraint c3}
\label{app:c3_noise_geometry}

\begin{figure}[!ht]
    \centering
    \includegraphics[width=\linewidth]
    {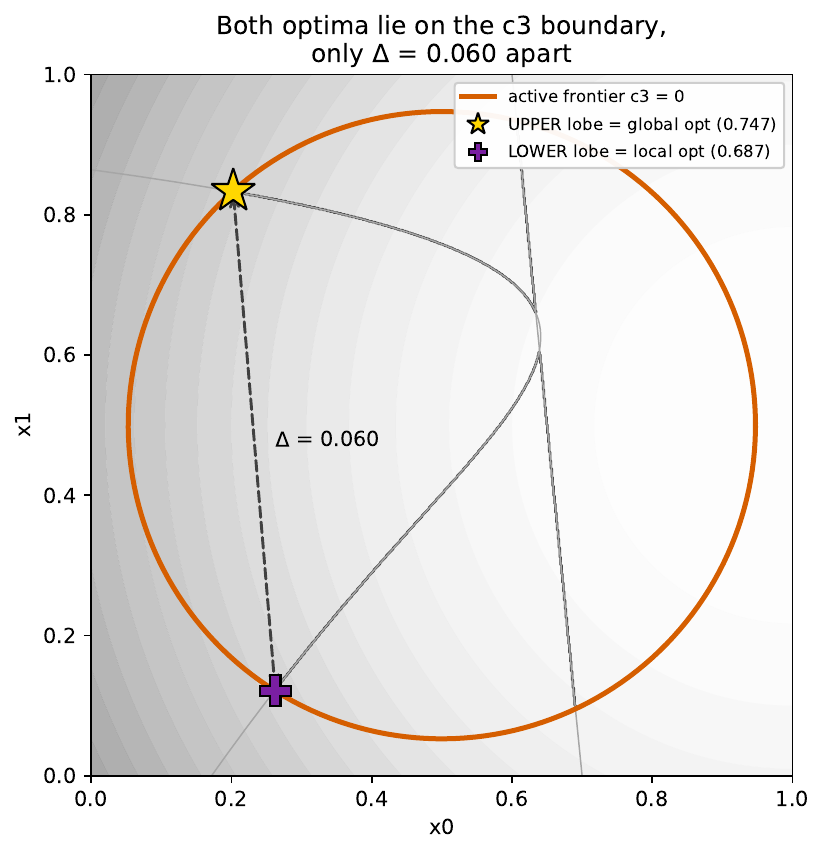}

    \vspace{0.25em}

    \includegraphics[width=\linewidth]
    {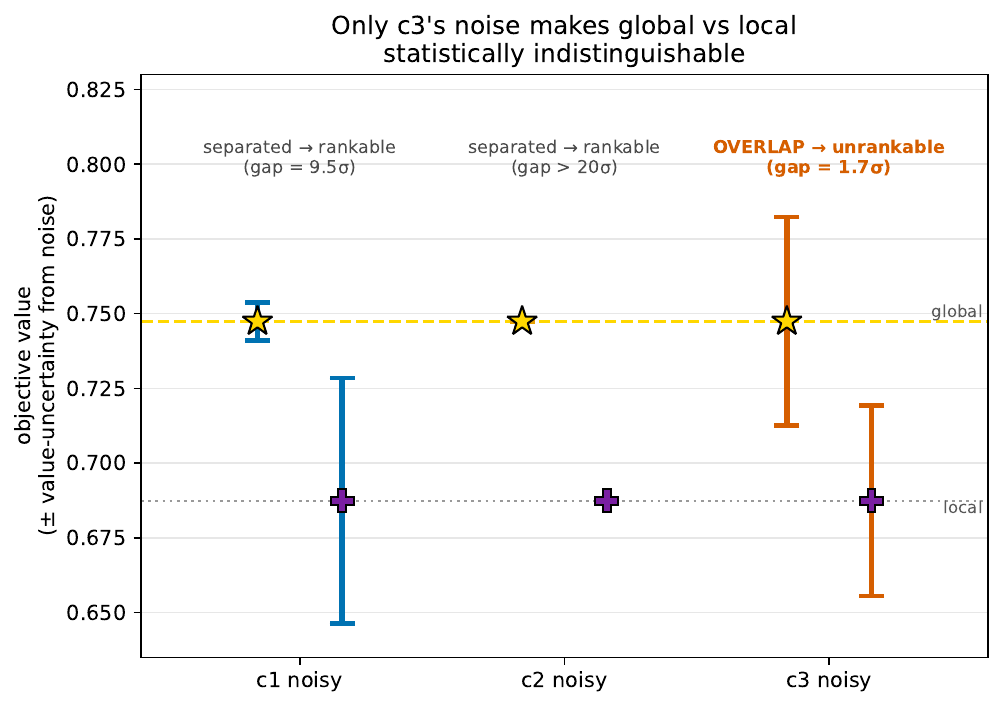}

    \caption{
    Geometric effect of noise on $c_3$.
    \textbf{Top:} the global and local optima lie on the active boundary
    $c_3(x)=0$; $\Delta_f$ denotes their difference in objective value.
    \textbf{Bottom:} objective values with the propagated first-order
    uncertainty induced by noise on each constraint. The intervals
    remain separated for noisy $c_1$, while $c_2$ is slack and has no
    local first-order effect. Only noisy $c_3$ produces overlapping
    intervals, making the two optima difficult to rank.
    }
    \label{fig:c3_noise_geometry}
\end{figure}

Figure~\ref{fig:c3_noise_geometry} explains why noise on $c_3$ causes
the largest performance degradation. The feasible region contains two
competing solutions on the boundary $c_3(x)=0$: the global optimum
$x_{\mathrm{U}}$ and a local optimum $x_{\mathrm{L}}$. Their
objective-value gap is
\[
\Delta_f=f(x_{\mathrm{U}})-f(x_{\mathrm{L}}),
\]
which measures their difference in objective value.

Consider a point $x$ on an active constraint boundary,
$c_k(x)=0$, observed with error
$\epsilon_k\sim\mathcal{N}(0,\sigma_{\epsilon,k}^2)$. The boundary
suggested by the noisy observation passes through a nearby point
$x+\Delta x$ satisfying
\[
c_k(x+\Delta x)+\epsilon_k\approx0.
\]
A first-order expansion therefore gives
\begin{equation}
\begin{aligned}
c_k(x)+\nabla c_k(x)^\top\Delta x+\epsilon_k 
&\approx 0\\
\nabla c_k(x)^\top\Delta x
&\approx-\epsilon_k,
\end{aligned}
\label{eq:noisy_boundary_linearisation}
\end{equation}
where the second line follows from $c_k(x)=0$. Because the boundary $c_k(x)=0$ is a level set, its gradient
$\nabla c_k(x)$ is perpendicular to the boundary. A displacement
tangent to the boundary therefore leaves $c_k(x)$ unchanged to first
order, whereas a displacement in the normal direction changes its
value. Hence, the
minimum-norm displacement has the form
$\Delta x=\alpha\nabla c_k(x)$. Substitution into
Eq.~\ref{eq:noisy_boundary_linearisation} gives
\begin{equation}
\Delta x
\approx
-\epsilon_k
\frac{\nabla c_k(x)}
{\lVert\nabla c_k(x)\rVert^2},
\qquad
\lVert\Delta x\rVert
\approx
\frac{|\epsilon_k|}
{\lVert\nabla c_k(x)\rVert}.
\label{eq:boundary_noise_displacement}
\end{equation}
Thus, the same observation error produces a larger boundary displacement
when the constraint gradient is small.

Linearising the objective and substituting
Eq.~\ref{eq:boundary_noise_displacement} yields
\begin{equation}
\begin{aligned}
\Delta f
&\coloneqq f(x+\Delta x)-f(x)\\
&\approx
-\epsilon_k
\frac{\nabla f(x)^\top\nabla c_k(x)}
{\lVert\nabla c_k(x)\rVert^2}
\equiv A_k(x)\epsilon_k .
\end{aligned}
\label{eq:objective_noise_linearisation}
\end{equation}
Since $\epsilon_k$ is Gaussian,
$\Delta f$ is approximately Gaussian with variance
$u^2_k(x) = A_k(x)^2\sigma_{\epsilon,k}^2$. Its standard deviation is therefore
\begin{equation}
u_k(x)
=
|A_k(x)|\sigma_{\epsilon,k}
=
\frac{
\left|\nabla f(x)^\top\nabla c_k(x)\right|
}{
\lVert\nabla c_k(x)\rVert^2
}
\sigma_{\epsilon,k}.
\label{eq:objective_noise_propagation}
\end{equation}
Equivalently, Eq.~\ref{eq:objective_noise_propagation} can be written as
\[
u_k(x)
=
\underbrace{\sigma_{\epsilon,k}}_{\text{noise magnitude}}
\;
\underbrace{\frac{1}{\lVert\nabla c_k(x)\rVert}}_
{\text{boundary sensitivity}}
\;
\underbrace{
\left|
\nabla f(x)^\top
\frac{\nabla c_k(x)}
{\lVert\nabla c_k(x)\rVert}
\right|
}_{\text{objective sensitivity across the boundary}}.
\]
The first term measures the amount of observation noise: larger noise
produces greater uncertainty in the inferred boundary. The second term
measures how strongly this noise is converted into spatial displacement:
a shallow boundary has a small constraint gradient and is therefore more
sensitive to perturbations. The final term is the magnitude of the
objective derivative in the normal direction of the boundary. It is
large when moving across the boundary changes the objective rapidly and
vanishes when the objective gradient is tangent to the boundary. Hence,
even a source with small observation noise may induce substantial
objective uncertainty if its active boundary is shallow and strongly
aligned with the direction of objective variation.

This is a local analysis for active constraints. If $c_k(x)<0$ with a
non-negligible margin, its boundary does not define the local feasible
frontier at $x$; a small perturbation of that distant boundary therefore
does not move the local solution, and its first-order contribution is
taken as zero.

Figure~\ref{fig:c3_noise_geometry} (Bottom) shows
$f(x_{\mathrm{U}})\pm u_k(x_{\mathrm{U}})$ and
$f(x_{\mathrm{L}})\pm u_k(x_{\mathrm{L}})$. Although $c_1$ is noisy,
its boundary is steep near the global optimum, so the two solutions
remain distinguishable. Constraint $c_2$ is slack at both solutions and
has negligible local influence. By contrast, $c_3$ is active and
shallow at both lobes, so its noise produces uncertainty comparable to
$\Delta_f$ and causes the intervals to overlap. The optimisation may
therefore recommend the inferior but feasible lower lobe. The gap ratios
shown in the figure compare $\Delta_f$ with the propagated uncertainty
at the global optimum and are local sensitivity diagnostics rather than
formal confidence levels.

\subsection{Additional Heterogeneous-Cost Results}
\label{app:heterogeneous_costs}

We additionally evaluate heterogeneous source costs on the Mystery and
constrained Branin problems. Each problem contains one objective and
one constraint. We consider two complementary settings: an expensive
objective, with $b_0=5$ and $b_1=1$, and an expensive constraint, with
$b_0=1$ and $b_1=5$. dcKG is compared with cKG, cEI, coupled and
decoupled PESC, UCB-C, and UCB-D. All results are computed over 40 independent
runs and are reported as opportunity cost against the total budget
consumed.

\begin{figure}[t]
    \centering
    \includegraphics[width=\linewidth]{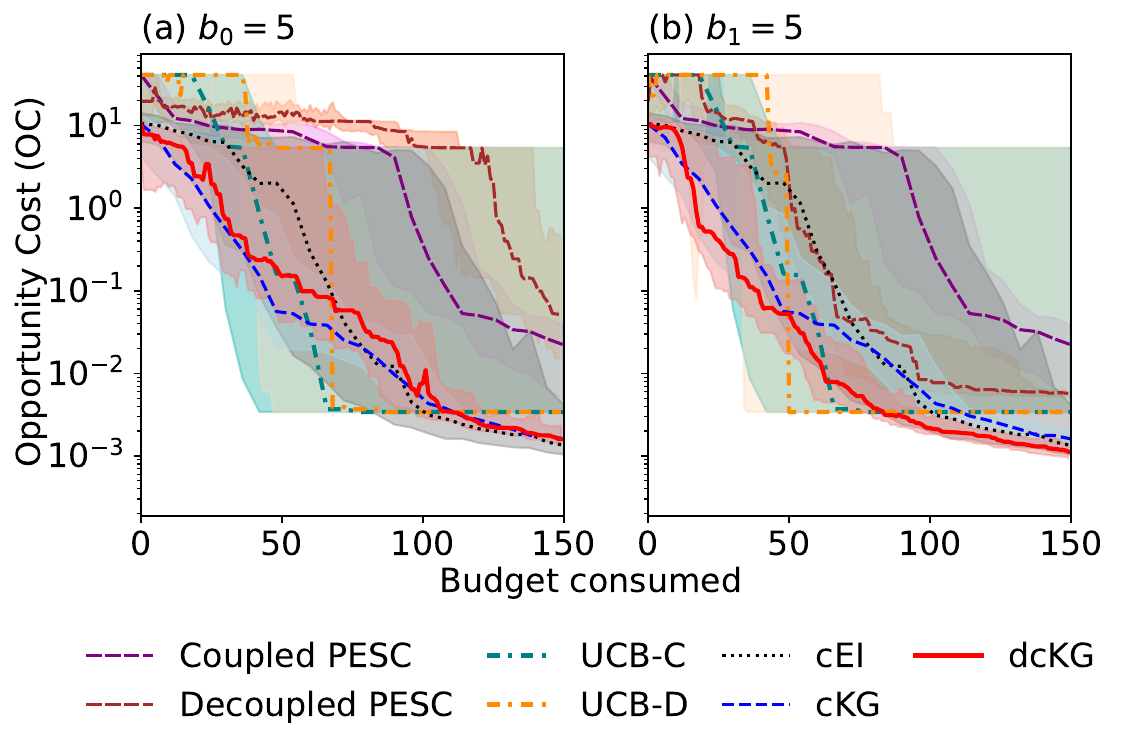}
    \caption{Mystery function: opportunity cost versus budget consumed
    under heterogeneous evaluation costs.
    \textbf{(a)} $b_0=5$, $b_1=1$;
    \textbf{(b)} $b_0=1$, $b_1=5$.}
    \label{fig:mystery_costs}
\end{figure}

Figure~\ref{fig:mystery_costs} presents the results for the Mystery
problem. When the constraint is expensive, dcKG attains the lowest
opportunity cost from roughly the middle of the budget onwards, by
balancing the information provided by each source against its
evaluation cost. When the objective is expensive, dcKG, cKG, and cEI
reach a similar final opportunity cost, with cKG converging more
rapidly during the earlier iterations. In both configurations, UCB-C
and UCB-D reduce the opportunity cost quickly early on, but stagnate
at a higher level than dcKG, cKG, and cEI reach by the end of the
budget. Coupled and decoupled PESC remain behind the other methods
throughout.

\begin{figure}[t]
    \centering
    \includegraphics[width=\linewidth]{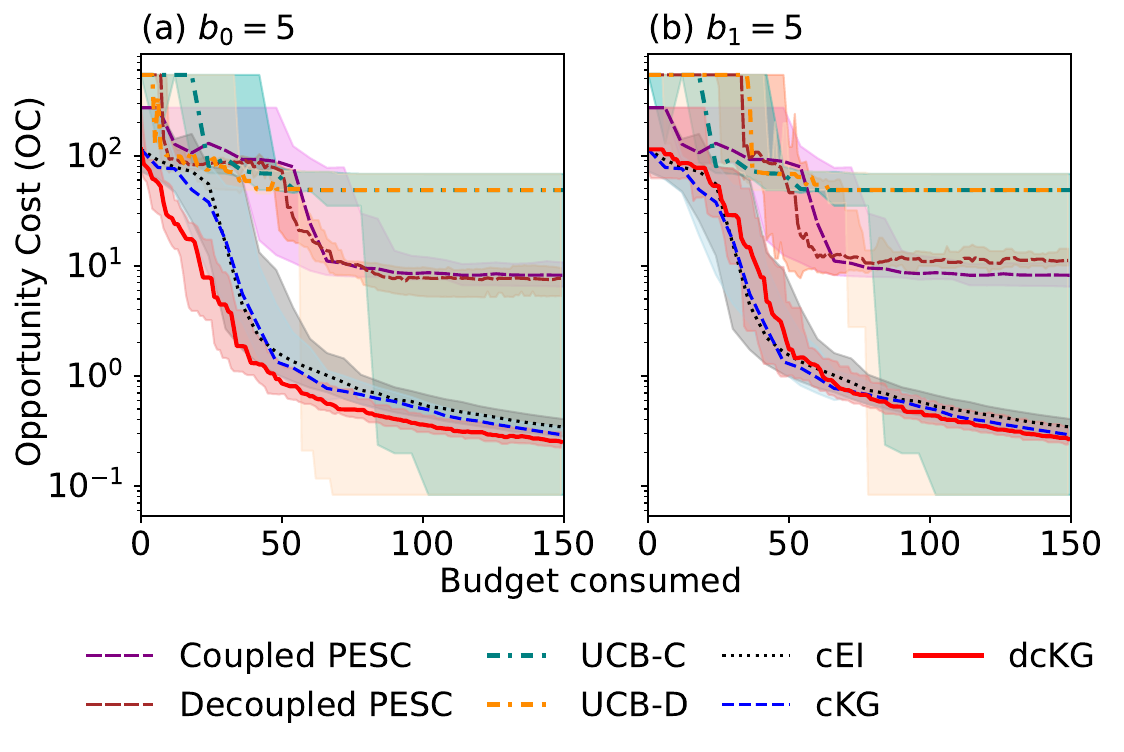}
    \caption{Constrained Branin: opportunity cost versus budget
    consumed under heterogeneous evaluation costs.
    \textbf{(a)} $b_0=5$, $b_1=1$;
    \textbf{(b)} $b_0=1$, $b_1=5$.}
    \label{fig:branin_costs}
\end{figure}

Figure~\ref{fig:branin_costs} shows the corresponding results for
constrained Branin. When the objective is more expensive than the
constraint, dcKG achieves the lowest opportunity cost over most of the
budget. This reflects the ability of dcKG to continue refining the
feasible region without paying for an objective evaluation at every
iteration. When the constraint is expensive, cKG and cEI progress
faster during the early iterations, while dcKG reaches a comparable or
slightly lower opportunity cost by the end of the budget. In both
configurations, PESC, UCB-C, and UCB-D stagnate at a
higher opportunity cost.

\subsection{Redundant Constraints}
\label{app:redundant_constraints}

\begin{figure}[t]
    \centering
    \includegraphics[width=\linewidth]
    {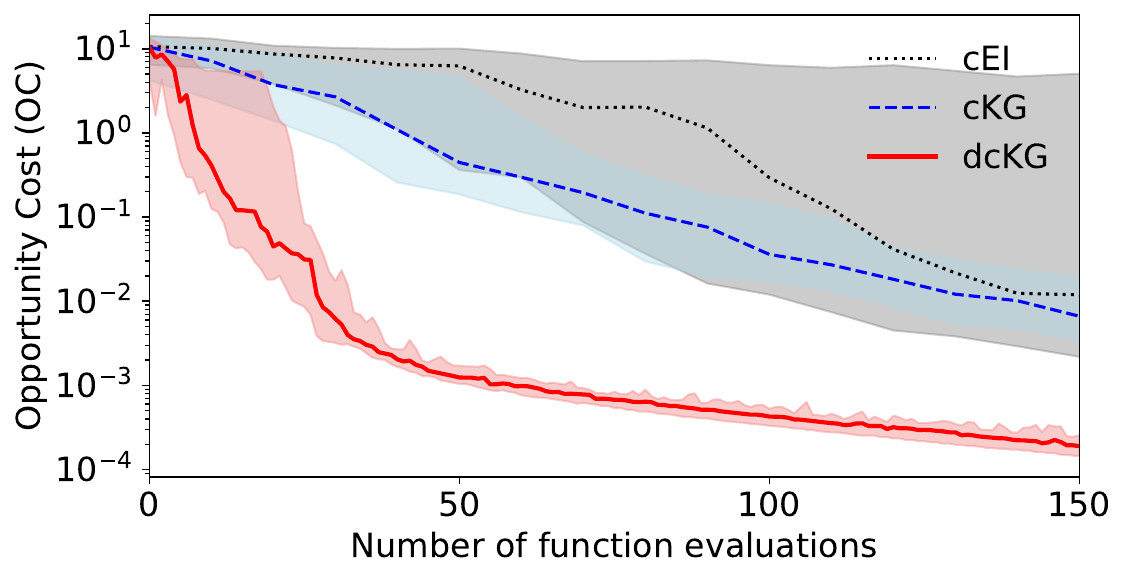}

    \vspace{0.6em}

    \includegraphics[width=\linewidth]
    {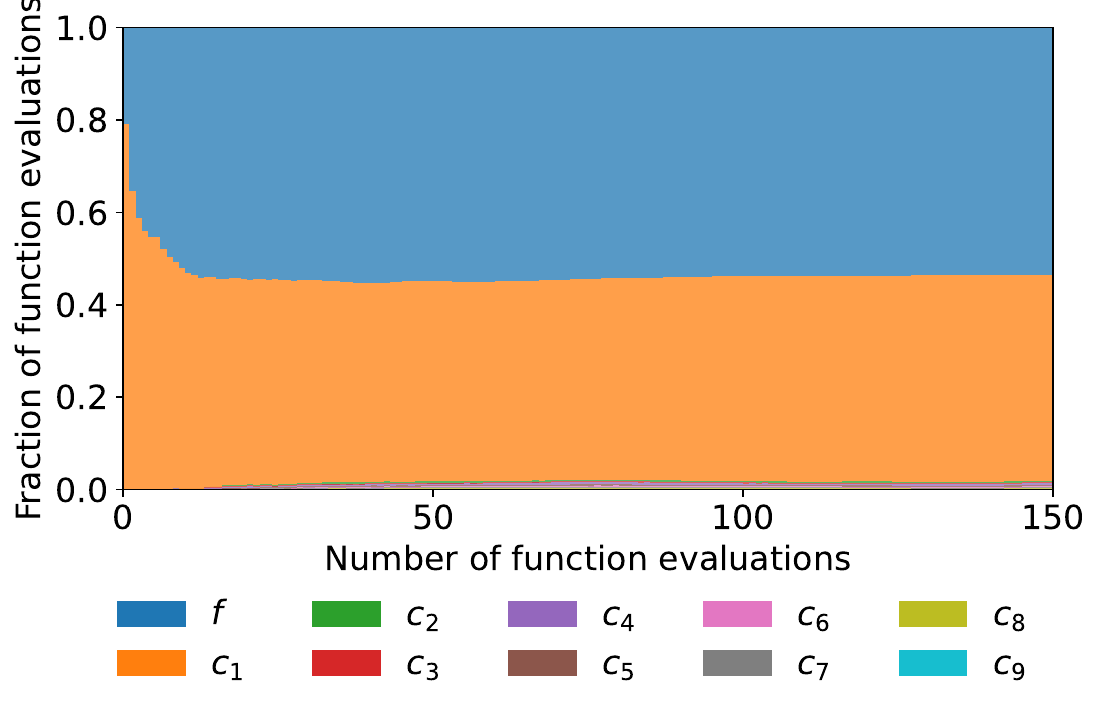}

    \caption{Mystery problem with eight redundant constraints.
    \textbf{Top:} opportunity cost versus the number of function
    evaluations.
    \textbf{Bottom:} cumulative source evaluations by dcKG; evaluations
    from the initial joint design are omitted.}
    \label{fig:mystery_redundant}
\end{figure}

We augment the Mystery problem with eight constant constraints
($c_2$--$c_9$) that are satisfied throughout the design space, in
addition to the active constraint $c_1$. As shown in
Fig.~\ref{fig:mystery_redundant} (Top), dcKG converges substantially
faster than the coupled cEI and cKG baselines by selectively evaluating
the informative sources. After the initial joint design, dcKG assigns
no further evaluations to any of the eight redundant constraints and
directs the remaining budget towards the objective and $c_1$
[Fig.~\ref{fig:mystery_redundant} (Bottom)]. In contrast, the coupled
baselines evaluate every source at each selected location and therefore
continue to incur the cost of the redundant constraints.

\section{Global Consistency of dcKG}
\label{app:consistency}

This section establishes a consistency result for the dcKG policy. In
particular, we show that under noisy observations, the policy
asymptotically recommends the global optimiser as the number of
source-selection decisions tends to infinity. To begin, we recall the setting and introduce notation which will be used throughout the proof. We define the estimated performance
\[
G^t(x):=\mu_f^t(x)\,\mathrm{PF}^t(x)+M\left(1-\mathrm{PF}^t(x)\right),
\]
so that $M$ is the value assigned to an infeasible solution. We let $g_0=f$ and $g_k=c_k$ for $k \in \{ 1,\ldots,K \}$. We index the objective as
source $0$ and write $\mu_0^t=\mu_f^t$. Evaluating source $k$ at $x$
returns a noisy observation $y_k(x)=g_k(x)+\epsilon_k$, where
$\epsilon_k\sim\mathcal{N}(0,\sigma_{\epsilon,k}^2)$. We assume that the $\epsilon_{k}$ are
independent across sources and evaluations and that the $\sigma_{\epsilon,k}^2>0$ are fixed and known. The design space
$\mathcal{X}_{\mathrm{fin}}$ is finite\footnote{\citet{buckingham2025knowledge} has a proof for decoupled multi-objective Bayesian optimisation with linear scalarisation in continuous space. While decoupled objectives and decoupled constraints share some similarities, in multi-objective optimisation each source has value on its own, whereas constraints enter $G$ multiplicatively via probability of feasibility. This leads to the chicken-and-egg problem, has no multi-objective analogue and motivates our selectively coupled proposal. It also makes constraint fantasies non-affine and $G$’s limit discontinuous, so neither acquisition nor proof transfer directly.
}, and its true feasible subset
\[
F_{\mathrm{fin}}
=
\{x\in\mathcal{X}_{\mathrm{fin}}:c_k(x)\leq0,\ \forall k=1,\ldots,K\}
\]
is non-empty. We assume $c_k(x)\neq0$ for all
$x\in\mathcal{X}_{\mathrm{fin}}$ and $k \in \{1,\ldots,K\}$. Let
\[
f^\star=\max_{x\in F_{\mathrm{fin}}}f(x),
\qquad
X^\star=\operatorname*{arg\,max}_{x\in F_{\mathrm{fin}}}f(x),
\]
and assume $M<f^\star$. The objective and constraints are modelled
independently through GPs with positive-definite covariance functions
and fixed hyperparameters. All acquisition values are exact
finite-domain values: the inner maximisation is taken over
$\mathcal{X}_{\mathrm{fin}}$ and expectations are exact.

\paragraph{Acquisition values.}
For $x\in\mathcal{X}_{\mathrm{fin}}$ and a non-empty set of sources
$S\subseteq\{0,\ldots,K\}$, a hypothetical evaluation of the sources in
$S$ at $x_{t+1}=x$ updates each source $k\in S$ according to Gaussian conditioning:
\[
\begin{aligned}
\mu_k^{t+1}(x')&=\mu_k^t(x')+\widetilde{\sigma}_k^t(x',x)Z_k,\\
\widetilde{\sigma}_k^t(x',x)
&=\frac{C_k^t(x',x)}{\sqrt{v_k^t(x)+\sigma_{\epsilon,k}^2}},
\end{aligned}
\]
with independent $Z_k\sim\mathcal{N}(0,1)$. Sources outside $S$ are
left unchanged. We define
\[
\mathrm{KG}_t(x;S)
=
\mathbb{E}\Big[
G_\star^{t+1}-G^{t+1}(x_r^t)
\;\Big|\;
\substack{x_{t+1}=x\\ S_{t+1}=S}
\Big]\geq0,
\]
where $G_\star^{t+1}=\max_{x'\in\mathcal{X}_{\mathrm{fin}}}G^{t+1}(x')$. Then
\[
\begin{aligned}
\mathrm{dcKG}_t^k(x)&=\mathrm{KG}_t\bigl(x;\{k\}\bigr),\\
\mathrm{cKG}_t(x)&=\mathrm{KG}_t\bigl(x;\{0,\ldots,K\}\bigr).
\end{aligned}
\]
The updates of different sources are driven by independent variables,
and $\mathbb{E}[\mu_0^{t+1}]=\mu_0^t$ and
$\mathbb{E}[\mathrm{PF}_k^{t+1}]=\mathrm{PF}_k^t$, so
$\mathbb{E}[G^{t+1}(x')]=G^t(x')$. Hence
\[
\mathrm{KG}_t(x;S)
=
\mathbb{E}\bigl[G_\star^{t+1}\bigr]-G_\star^t,
\]
which does not depend on which maximiser of $G^t$ is used as $x_r^t$.

\paragraph{Policy.}
Let $b_c=\sum_{k=0}^{K}b_k$ be the cost of evaluating every source. At
decision $t$, the policy forms three kinds of proposals.
\begin{enumerate}
\item[(i)] \emph{Source-specific.} For each $k$, evaluate source $k$ at
a maximiser of
\(
A_t^k(x)=\mathrm{dcKG}_t^k(x)/b_k.
\)
\item[(ii)] \emph{Full coupled.} Let $x_c^\star$ maximise
$\mathrm{cKG}_t$, and evaluate every source at $x_c^\star$, with score
\(
A_t^c=\mathrm{cKG}_t(x_c^\star)/b_c.
\)
\item[(iii)] \emph{Reduced coupled.} At the same $x_c^\star$, evaluate
the sources in
\(
S_{t+1}^c=\{0\}\cup\mathcal{K}(x_c^\star),
\)
where
\(
\mathcal{K}(x_c^\star)
=\{k\in\{1,\ldots,K\}:\mathrm{PF}_k^t(x_c^\star)<1-\delta\}.
\)
Its score is
\[
A_t^{c,\delta}
=
\frac{\mathrm{KG}_t(x_c^\star;S_{t+1}^c)}
{b_0+\sum_{k\in\mathcal{K}(x_c^\star)}b_k}.
\]
\end{enumerate}
The proposal attaining
\[
A_t^\star
=
\max\left\{
\max_{k \in \{ 0,\ldots,K\} }\ \max_{x\in\mathcal{X}_{\mathrm{fin}}}A_t^k(x),\;
A_t^c,\;
A_t^{c,\delta}
\right\}
\]
is executed, with ties broken deterministically, and the GPs of the
evaluated sources are updated. Each score is the expected improvement of
the evaluation actually performed, divided by the cost of that
evaluation.

The noise model is equivalent to the following. For each pair $(x,k)$,
let $\epsilon_{x,k,1},\epsilon_{x,k,2},\ldots$ be independent
$\mathcal{N}(0,\sigma_{\epsilon,k}^2)$ variables, and let the $i$-th
evaluation of source $k$ at $x$ return $g_k(x)+\epsilon_{x,k,i}$. This is
equivalent because the policy chooses each evaluation as a deterministic
function of past observations. Let $N_t(x,k)$ denote the number of
evaluations of source $k$ at $x$ up to decision $t$.

\paragraph{Structure of the proof.}
We outline the structure of the proof. First we prove that along any run, the posterior converges almost surely
(Lemma~\ref{lemma:limit_posterior}). In the limit, every source
evaluated infinitely often at a location is known exactly there, and no two points at which a source has been evaluated finitely often are exactly correlated. This will allow us to reason in the proof about this limiting posterior, rather than iterate by iterate along a given run. We also prove a continuity under the limit, whereby the estimated performance and all acquisition values converge to their values under this limiting posterior (Lemma~\ref{lemma:values_converge}). 

We prove that repeated evaluation of a source leads to a non-normalised acquisition value of zero in the limit, and that as a result
largest value $A_t^\star$ tends to zero
(Lemma~\ref{lemma:max_acquisition_vanishes}). The source-specific and full coupled proposals are available at
every decision, so we find that every $\mathrm{dcKG}$ and $\mathrm{cKG}$ value
vanishes under the limiting posterior
(Corollary~\ref{cor:values_vanish}). Finally, we prove an identification lemma showing that under this limiting posterior, vanishing acquisition values imply
that every maximiser of the estimated performance is optimal
(Lemma~\ref{lemma:identification}). We can leverage the finite domain to then conclude that maximisers of the estimated performance are eventually maximisers of the limiting $G$, and hence optimal
(Theorem~\ref{thm:noisy_dckg_consistency}).

The first lemma provides the object on which the rest of the argument
operates. Instead of tracking the posterior along the run, we show that
it converges to a limiting posterior and describe the properties of this posterior.

\begin{lemma}
% [Limiting posterior]
\label{lemma:limit_posterior}
Almost surely, for every $k$, the posterior means $\mu_k^t$ and covariances $C_k^t$ converge to limits $\mu_k^\infty$ and $C_k^\infty$. Let
\[
    F_k^\infty
    =
    \bigl\{
        x\in\mathcal{X}_{\mathrm{fin}}:
        N_t(x,k)\not\to\infty
    \bigr\},
\]
the set of locations at which constraint $k$ is evaluated only finitely many times. Then:

\begin{enumerate}
    \item[(a)] if $N_t(x,k)\to\infty$, then $\mu_k^\infty(x)=g_k(x)$ and $v_k^\infty(x)=0$;
    \item[(b)] $C_k^\infty(F_k^\infty,F_k^\infty)\succ0$.
\end{enumerate}
In particular, $v_k^\infty(x)=0$ if and only if $N_t(x,k)\to\infty$, and for all distinct $x,x'\in F_k^\infty$,

\[
    C_k^\infty(x,x')^2
    <
    v_k^\infty(x)\,v_k^\infty(x').
\]
\end{lemma}

\begin{proof}
Stack the values of all sources into the vector $\theta=(g_k(x))_{k,\,x\in\mathcal{X}_{\mathrm{fin}}}$. Under the prior, $\theta$ is Gaussian with block-diagonal, positive-definite covariance, and each evaluation observes some component of $\theta$ with independent noise. Let $\mathcal{F}_t$ be the $\sigma$-algebra generated by the observations up to decision $t$, and let $\mathcal{F}_\infty=\sigma\bigl(\bigcup_t\mathcal{F}_t\bigr)$. As in \citet[Lemma~A.5]{frazier2009knowledge}, $\mathbb{E}[\theta\mid\mathcal{F}_t]$ and $\mathbb{E}[\theta\theta^\top\mid\mathcal{F}_t]$ are uniformly integrable martingales, and therefore converge almost surely to $\mathbb{E}[\theta\mid\mathcal{F}_\infty]$ and $\mathbb{E}[\theta\theta^\top\mid\mathcal{F}_\infty]$. Hence $\mu_k^t$ and $C_k^t$ converge, and $\mu_k^\infty$ and $C_k^\infty$ are the conditional mean and covariance of $g_k$ given $\mathcal{F}_\infty$.

\emph{Part (a).} Suppose $N_t(x,k)\to\infty$. As in \citet[Lemma~A.7]{frazier2009knowledge}, the average of the first $n$ evaluations of source $k$ at $x$,
\[
    g_k(x)+\frac{1}{n}\sum_{i\leq n}\epsilon_{x,k,i},
\]
converges almost surely to $g_k(x)$ by the strong law of large numbers. Thus $g_k(x)$ is $\mathcal{F}_\infty$-measurable, so $\mu_k^\infty(x)=g_k(x)$ and $v_k^\infty(x)=0$.

\emph{Part (b).} Fix $k$ and assume $F_k^\infty$ is non-empty (otherwise there is nothing to prove). For $z\in F_k^\infty$, let $n_z=\lim_{t\to\infty}N_t(z,k)<\infty$, and let $Y$ collect the observations $g_k(z)+\epsilon_{z,k,i}$, $z\in F_k^\infty$, $i\leq n_z$. Then by standard Gaussian conditioning
\begin{align}
    V
    &=
    \mathrm{Cov}\Bigl(
        (g_k(z))_{z\in F_k^\infty}
        \;\Big|\;
        g_k(z),\ z\in\mathcal{X}_{\mathrm{fin}}\setminus F_k^\infty;\ Y
    \Bigr) 
    \\
    &=
    \Bigl(
        Q^{-1}
        +
        \operatorname{diag}\bigl(n_z/\sigma_{\epsilon,k}^2\bigr)_{z\in F_k^\infty}
    \Bigr)^{-1}
    \succ0,
\end{align}
where $Q$ is the prior covariance of $(g_k(z))_{z\in F_k^\infty}$ given $g_k(z)$, $z\in\mathcal{X}_{\mathrm{fin}}\setminus F_k^\infty$, which is positive definite because the prior covariance of $g_k$ on $\mathcal{X}_{\mathrm{fin}}$ is.

Conditional on the realised evaluation history, $C_k^t$ is obtained by ordinary Gaussian conditioning on the source-$k$ observations made up to decision $t$, as if their locations had been fixed in advance; the other sources play no role because the sources are independent. Each of these observations either belongs to $Y$ or is made at a location outside $F_k^\infty$, where the exact value of $g_k$ is at least as informative. Since Gaussian conditional covariances do not depend on the observed values, conditioning on more information cannot increase them. Hence
\[
    C_k^t(F_k^\infty,F_k^\infty)\succeq V
    \qquad
    \text{for every } t,
\]
and letting $t\to\infty$ gives $C_k^\infty(F_k^\infty,F_k^\infty)\succeq V\succ0$.

For the final part of the lemma, by (a), $v_k^\infty(x)=0$ whenever $N_t(x,k)\to\infty$; by (b), $v_k^\infty(x)>0$ for every $x\in F_k^\infty$. For distinct $x,x'\in F_k^\infty$, the $2\times2$ principal submatrix of $C_k^\infty$ on $\{x,x'\}$ is positive definite by (b), so its determinant $v_k^\infty(x)\,v_k^\infty(x')-C_k^\infty(x,x')^2$ is strictly positive.
\end{proof}

In the limit, $\mathrm{PF}_k^\infty(x)=\mathbb{I}\{\mu_k^\infty(x)<0\}$
whenever $v_k^\infty(x)=0$. We write $G^\infty$, $\mathrm{KG}_\infty$,
$\mathrm{dcKG}_\infty^k$ and $\mathrm{cKG}_\infty$ for the quantities
computed from the limiting posterior.

The next lemma lets us transfer statements between the run and the
limit. It also records the basic fact that observing sources that are
already known exactly is worthless.

\begin{lemma}
\label{lemma:values_converge}
Almost surely, for all $x$ and $S$, $G^t(x)\to G^\infty(x)$ and
$\mathrm{KG}_t(x;S)\to\mathrm{KG}_\infty(x;S)$. Moreover, $\mathrm{KG}_\infty(x;S)=0$ whenever $v_k^\infty(x)=0$ for every $k\in S$.
\end{lemma}

\begin{proof}
Fix an outcome in the probability-one event on which the conclusions of
Lemma~\ref{lemma:limit_posterior} hold. All statements below are then
deterministic, and the constants introduced may depend on this outcome.
Since $\mathcal{X}_{\mathrm{fin}}$ and the collection of source sets are
finite, it suffices to fix $x$ and $S$.

The map $(\mu,v)\mapsto\Phi(-\mu/\sqrt v)$, extended by
$\mathbb{I}\{\mu<0\}$ at $v=0$, is continuous except at $\mu=v=0$. By
Lemma~\ref{lemma:limit_posterior}(a), $v_k^\infty(x)=0$ implies
$\mu_k^\infty(x)=c_k(x)\neq0$. Hence $\mathrm{PF}^t\to\mathrm{PF}^\infty$
and $G^t\to G^\infty$.

For $z\in\mathbb{R}^S$, let $\mu_k^{t,+}(\cdot\,;z)$, $v_k^{t,+}$ and
$\mathrm{PF}_k^{t,+}(\cdot\,;z)$ denote the posterior quantities after the
hypothetical evaluation of the sources in $S$ at $x$ with $Z_k=z_k$,
given by Eq.~\ref{eq:reparam} with update amplitude
$\widetilde{\sigma}_k^t(\cdot,x)$ for $k\in S$ and left unchanged for
$k\notin S$. Write $G^{t+1}(\cdot\,;z)$ for the resulting performance and
$G_\star^{t+1}(z)=\max_{x'}G^{t+1}(x';z)$. The superscript $\infty,+$
denotes the same quantities computed from the limiting posterior. Since

\begin{align}
    G^{t+1}(x';z)&=\mathrm{PF}^{t,+}(x';z)\,\mu_0^{t,+}(x';z) \\
     &\hspace{1cm} + \left( 1-\mathrm{PF}^{t,+}(x';z) \right) M
\end{align}

is a convex combination of
$\mu_0^{t,+}(x';z)$ and $M$,
\begin{align}
|G^{t+1}(x';z)|
&\leq
|M|+|\mu_0^{t,+}(x';z)| \\
&\leq
|M|+|\mu_0^t(x')|+|\widetilde{\sigma}_0^t(x',x)|\,|z_0|.
\end{align}

Note that $|\widetilde{\sigma}_0^t(x',x)|\leq\sqrt{v_0^t(x')}$, and conditioning
never increases a Gaussian variance, so
$v_0^t(x')\leq\kappa_0(x',x')$, the prior variance of the objective.
Moreover, $\mu_0^t(x')$ converges for each of the finitely many $x'$ and
is therefore bounded along the run. Set
\[
B=\sup_{t}\max_{x'\in\mathcal{X}_{\mathrm{fin}}}|\mu_0^t(x')|<\infty,
\qquad
\bar{s}=\max_{x'\in\mathcal{X}_{\mathrm{fin}}}\sqrt{\kappa_0(x',x')}.
\]
Taking the maximum over all $x'$, we obtain for all
$t$ and all $z\in\mathbb{R}^S$ that

\begin{equation}
|G_\star^{t+1}(z)|\leq g(z):=|M|+B+\bar{s}\,|z_0|.
\label{eq:dominating_function}
\end{equation}
Writing
$\varphi_S(z)=\prod_{k\in S}\phi(z_k)$ for the standard Gaussian density
on $\mathbb{R}^S$, the function $g$ is integrable:
\[
\int_{\mathbb{R}^S}g(z)\,\varphi_S(z)\,dz
=|M|+B+\bar{s}\sqrt{2/\pi}<\infty.
\]

Note that this bound does not
depend on $t$. By the identity established in the definition of the acquisition values,

\begin{equation}
\mathrm{KG}_t(x;S)
=
\int_{\mathbb{R}^S}G_\star^{t+1}(z)\,\varphi_S(z)\,dz
-G_\star^t.
\label{eq:kg_integral}
\end{equation}
The same identity holds under the limiting posterior, because it uses
only $\mathbb{E}[\mu_0^{+}(x')]=\mu_0(x')$ and
$\mathbb{E}[\mathrm{PF}_k^{+}(x')]=\mathrm{PF}_k(x')$, which hold for any
Gaussian posterior, including at points of zero variance, where
$\mathrm{PF}_k^{+}$ is constant. Thus
$\mathrm{KG}_\infty(x;S)
=\int G_\star^{\infty,+}(z)\,\varphi_S(z)\,dz-G_\star^\infty$.
By continuity, the integrands
$G_\star^{t+1}\varphi_S$ converge pointwise to
$G_\star^{\infty,+}\varphi_S$, and by \eqref{eq:dominating_function}
they are dominated by the integrable function $g\varphi_S$. The dominated
convergence theorem therefore gives
\[
\int_{\mathbb{R}^S}G_\star^{t+1}(z)\,\varphi_S(z)\,dz
\longrightarrow
\int_{\mathbb{R}^S}G_\star^{\infty,+}(z)\,\varphi_S(z)\,dz.
\]
Combined with $G_\star^t\to G_\star^\infty$, \eqref{eq:kg_integral}
yields $\mathrm{KG}_t(x;S)\to\mathrm{KG}_\infty(x;S)$.

It remains to show that
$\mathrm{KG}_\infty(x;S)=0$ when $v_k^\infty(x)=0$ for every $k\in S$. If $v_k^\infty(x)=0$ for every $k\in S$, the Cauchy--Schwarz
inequality gives $C_k^\infty(\cdot,x)=0$, so the hypothetical evaluation
leaves the limiting posterior unchanged, and
$\mathrm{KG}_\infty(x;S)=0$.
\end{proof}

The next lemma shows that a proposal
executed infinitely often learns everything it evaluates, and its score
must vanish.

\begin{lemma}
\label{lemma:max_acquisition_vanishes}
Almost surely, $A_t^\star\to0$.
\end{lemma}

\begin{proof}
Every executed proposal evaluates a set of sources $S$ at a location
$x$, and its score is $\mathrm{KG}_t(x;S)/\sum_{k\in S}b_k$. Suppose that
$A_t^\star\geq\varepsilon>0$ at infinitely many decisions. There are
finitely many pairs $(x,S)$, so a subset of them is executed at infinitely
many of these decisions. For each element of this subset, every source in $S$ is then evaluated
infinitely often at $x$. By Lemmas~\ref{lemma:limit_posterior}(a)
and~\ref{lemma:values_converge},
$\mathrm{KG}_t(x;S)\to\mathrm{KG}_\infty(x;S)=0$, which contradicts the
score being at least $\varepsilon$ infinitely often.
\end{proof}

Lemma~\ref{lemma:max_acquisition_vanishes} concerns the executed scores
only. The full coupled proposal is always among the candidates, so it
yields vanishing values at every location, not only at the locations
that are evaluated.

\begin{corollary}
\label{cor:values_vanish}
Almost surely,
\(
\mathrm{dcKG}_\infty^k(x)=\mathrm{cKG}_\infty(x)=0
\)
for all $x\in\mathcal{X}_{\mathrm{fin}}$ and $k=0,\ldots,K$.
\end{corollary}

\begin{proof}
Since $x_c^\star$ maximises $\mathrm{cKG}_t$, we have, for every $x$,
\[
0\leq A_t^k(x)\leq A_t^\star,
\qquad
0\leq\frac{\mathrm{cKG}_t(x)}{b_c}\leq A_t^c\leq A_t^\star.
\]
Lemmas~\ref{lemma:values_converge}
and~\ref{lemma:max_acquisition_vanishes} complete the proof.
\end{proof}

Finally, we show that if no acquisition value is positive under a
limiting posterior, the recommendation is optimal, even if
the feasibility of candidates that cannot affect the decision remains
uncertain. The key observation in the proof is that a zero
acquisition value means that the current recommendation remains a
maximiser in every fantasised outcome
(Lemma~\ref{lemma:zero_value_robust}). To reach a contradiction, it is
therefore enough to exhibit one evaluation and one tail of outcomes in
which another candidate overtakes the recommendation.

\begin{lemma}
\label{lemma:zero_value_robust}
Consider a posterior satisfying (a) of Lemma~\ref{lemma:limit_posterior},
let $x_r$ maximise $G$, and fix $x\in\mathcal{X}_{\mathrm{fin}}$ and a
non-empty $S\subseteq\{0,\ldots,K\}$. Write $G_z^{+}$ for the fantasised
performance when $(Z_k)_{k\in S}=z\in\mathbb{R}^{S}$. If
$\mathrm{KG}(x;S)=0$, then
\[
G_z^{+}(x')\leq G_z^{+}(x_r)
\qquad
\text{for all } z\in\mathbb{R}^{S} \text{ and } x'\in\mathcal{X}_{\mathrm{fin}}.
\]
\end{lemma}

\begin{proof}
For each $x'$, the map $z\mapsto G_z^{+}(x')$ is continuous. 
% Indeed, the
% updated variance of source $k$ at $x'$ vanishes only if $v_k(x')=0$
% (proof of Lemma~\ref{lemma:values_converge}); in that case
% $C_k(x',x)=0$, so the updated mean is unchanged and equals
% $c_k(x')\neq0$ by (a).
Hence $h(z)=\max_{x'}G_z^{+}(x')-G_z^{+}(x_r)$ is continuous and non-negative. Since $\mathbb{E}[G_Z^{+}(x_r)]=G(x_r)=\max_{x'}G(x')$, we have $\mathbb{E}[h(Z)]=\mathrm{KG}(x;S)=0$. If $h(z_0)>0$ for some $z_0$, then $h>0$ on a neighbourhood of $z_0$. That neighbourhood has positive Gaussian probability, so the expectation would be positive. This contradicts the assumption that $KG(x;S)=0$, so $h\equiv0$.
\end{proof}

In the following lemma, we prove that if the limiting posterior satisfies (a) and (b) and has vanishing decoupled and coupled knowledge gradients, then every maximiser of the estimated performance is a maximiser of $f$.

\begin{lemma}
\label{lemma:identification}
Suppose a posterior satisfies (a) and (b) of
Lemma~\ref{lemma:limit_posterior}, and
$\mathrm{dcKG}^k(x)=\mathrm{cKG}(x)=0$ for every
$x\in\mathcal{X}_{\mathrm{fin}}$ and $k=0,\ldots,K$. Then every maximiser
of $G$ lies in $X^\star$.
\end{lemma}

\begin{proof}
Let $x_r$ maximise $G$ and fix $x^\star\in X^\star$. Suppose, for
contradiction, that $x_r\notin X^\star$, so that $x_r\neq x^\star$ and
$\mathcal{X}_{\mathrm{fin}}$ has at least two points. Recall two facts.
First, $v_k(x)=0$ forces $C_k(x,\cdot)=0$, by the Cauchy--Schwarz
inequality. Second, by (a) and $c_k\neq0$, $\mathrm{PF}_k(x)$ equals
$\mathbb{I}\{c_k(x)<0\}$ if $v_k(x)=0$ and lies in $(0,1)$ otherwise. In
particular, $\mathrm{PF}(x^\star)>0$.

% \emph{Step 1: the objective is known wherever feasibility is possible.}
We show that $v_0(x)=0$ whenever $\mathrm{PF}(x)>0$. Evaluating the
objective alone at $x$ leaves every $\mathrm{PF}$ unchanged and moves each
$G(x')$ along a line in $z$:
\begin{align}
G_z^{+}(x')&=G(x')+\beta_x(x')z,
\\
\beta_x(x')&=\frac{C_0(x',x)\,\mathrm{PF}(x')}{\sqrt{v_0(x)+\sigma_{\epsilon,0}^2}}.
\end{align}
By Lemma~\ref{lemma:zero_value_robust}, the line of every $x'$ lies below
that of $x_r$ for all $z$. Two lines with different slopes cross, so the
slopes coincide:
\[
\mathrm{PF}(x')\,C_0(x',x)=\mathrm{PF}(x_r)\,C_0(x_r,x)
\]

for all $x,x'\in\mathcal{X}_{\mathrm{fin}}$. That is, every row of the matrix
$W=\bigl(\mathrm{PF}(x')\,C_0(x',x)\bigr)_{x',x}$ equals the row indexed by $x_r$.
Let $P=\{x:\mathrm{PF}(x)>0,\ v_0(x)>0\}$ and suppose $P\neq\emptyset$. Every
row of $W$ indexed by $x'\notin P$ vanishes, because either
$\mathrm{PF}(x')=0$ or $C_0(x',\cdot)=0$. If such an $x'$ exists, then all
rows vanish, which contradicts $W(p,p)=\mathrm{PF}(p)\,v_0(p)>0$ for $p\in P$.
Otherwise $P=\mathcal{X}_{\mathrm{fin}}$, and
$W=\mathrm{diag}(\mathrm{PF})\,C_0$ is invertible by (b). But an
invertible matrix cannot have two identical rows. Hence $P=\emptyset$.

Consequently, $\mu_0(x^\star)=f^\star$ by (a), and
$G(x^\star)=M+(f^\star-M)\,\mathrm{PF}(x^\star)>M$. By maximality,
$G(x_r)\geq G(x^\star)>M$, so $\mathrm{PF}(x_r)>0$. Then
$\mu_0(x_r)=f(x_r)$ by (a).

% \emph{Step 2: the constraints are known at $x_r$.} 
Suppose $v_j(x_r)>0$ for some $j\geq1$. Write $\sigma=\sigma_{\epsilon,j}$, and evaluate
constraint $j$ alone at $x_r$. Only $\mathrm{PF}_j$ changes, so for
$x\in\{x^\star,x_r\}$,
\begin{align}
G_z^{+}(x)-M &= \underbrace{\left( \mu_0(x)-M \right) \prod_{i\neq j}\mathrm{PF}_i(x) }_{:= \kappa(x)} \mathrm{PF}_j^{+}(x;z),
\end{align}
where $\kappa(x^\star)$ and $\kappa(x_r)$ are positive because
$G(x^\star)>M$ and $G(x_r)>M$. Wherever $v_j(x)>0$, Gaussian conditioning
gives $\mathrm{PF}_j^{+}(x;z)=\Phi(-m_x-q_xz)$, with a constant $m_x$ and
\begin{align}
q_x &= \frac{C_j(x,x_r)}{\sqrt{v_j(x)\bigl(v_j(x_r)+\sigma^2\bigr)-C_j(x,x_r)^2}}, \\
q_{x_r} &= \frac{\sqrt{v_j(x_r)}}{\sigma} > 0.
\end{align} 

If $v_j(x^\star)=0$, then $\mathrm{PF}_j^{+}(x^\star;z)=\mathrm{PF}_j(x^\star)=1$
for every $z$, while $\mathrm{PF}_j^{+}(x_r;z)\to0$ as $z\to\infty$.
Otherwise, (b) gives $C_j(x^\star,x_r)^2<v_j(x^\star)\,v_j(x_r)$, which is
equivalent to $|q_{x^\star}|<q_{x_r}$. Note that for all $u\in\mathbb{R}$ and $\xi\geq0$,$\Phi(-u-\xi)\leq e^{-\xi(u+t/2)}\,\Phi(-u).
$ We will apply this inequality with $u=m_{x^\star}+q_{x^\star}z$ and
$\xi=(m_{x_r}-m_{x^\star})+(q_{x_r}-q_{x^\star})z$, which is non-negative
for large $z$. Since $u+\xi/2= \frac{1}{2} \left((m_{x^\star}+m_{x_r})+(q_{x^\star}+q_{x_r})z\right)$,

\begin{align}
\frac{\mathrm{PF}_j^{+}(x_r;z)}{\mathrm{PF}_j^{+}(x^\star;z)}
&\leq
\exp\left( -\frac{\xi}{2} \left( (m_{x^\star}+m_{x_r})+(q_{x^\star}+q_{x_r})z \right) \right) \\
&\longrightarrow 0
\quad\text{as } z\to\infty,
\end{align}
because $q_{x_r}-q_{x^\star}$ and $q_{x_r}+q_{x^\star}$ are both positive.
In both cases, $G_z^{+}(x^\star)>G_z^{+}(x_r)$ for all large $z$, which
contradicts Lemma~\ref{lemma:zero_value_robust}. Hence $v_j(x_r)=0$ for
every $j\geq1$, so $\mathrm{PF}(x_r)=\mathbb{I}\{x_r\in F_{\mathrm{fin}}\}$.
Since $\mathrm{PF}(x_r)>0$, we get $x_r\in F_{\mathrm{fin}}$. As
$x_r\notin X^\star$, $G(x_r)=f(x_r)<f^\star$.

% \emph{Step 3: contradiction at $x^\star$.} 
Since
$G(x^\star)\leq G(x_r)<f^\star$, we have $\mathrm{PF}(x^\star)<1$, so the
set $U=\{k\geq1:v_k(x^\star)>0\}$ is non-empty. Evaluate all sources at
$x^\star$. Every source has zero variance at $x_r$, so
$G_z^{+}(x_r)=f(x_r)$ for every $z$. At $x^\star$, the objective and the
constraints outside $U$ are known and unchanged. For $k\in U$, the updated
mean is 

\begin{equation}
    \mu_k(x^\star) + \frac{v_k(x^\star)z_k}{\sqrt{v_k(x^\star)+\sigma_{\epsilon,k}^2}},
\end{equation}

which tends to $-\infty$ as $z_k\to-\infty$, while the updated variance is fixed
and positive. Hence $G_z^{+}(x^\star)\to f^\star>f(x_r)$ as $z_k\to-\infty$
for all $k\in U$ simultaneously, which contradicts
Lemma~\ref{lemma:zero_value_robust}.
\end{proof}

The theorem combines these results. It also passes from the limiting
posterior back to the run, using the finite domain.

\begin{theorem}
\label{thm:noisy_dckg_consistency}
Under the assumptions above, for every fixed $\delta\in[0,1)$, almost
surely there exists a finite random decision index $T$ such that
\[
x_r^t\in\operatorname*{arg\,max}_{x\in F_{\mathrm{fin}}}f(x),
\qquad
\forall t\geq T.
\]
\end{theorem}

\begin{proof}
By Lemma~\ref{lemma:limit_posterior}, Corollary~\ref{cor:values_vanish}
and Lemma~\ref{lemma:identification}, almost surely every maximiser of
$G^\infty$ lies in $X^\star$. If every point of
$\mathcal{X}_{\mathrm{fin}}$ maximises $G^\infty$, the claim is
immediate. Otherwise, let $\gamma>0$ be the difference between
$\max_xG^\infty(x)$ and the largest value of $G^\infty$ at a
non-maximiser. By Lemma~\ref{lemma:values_converge} and the finiteness of
$\mathcal{X}_{\mathrm{fin}}$, there is a finite $T$ such that
$|G^t(x)-G^\infty(x)|<\gamma/2$ for all $x$ and all $t\geq T$. For such
$t$, every maximiser of $G^t$ maximises $G^\infty$, and hence lies in
$X^\star$.
\end{proof}

\section{Related Algorithms}

\subsection{Expected Improvement Acquisition Function}
The acquisition function in BO is used to predict how informative a new evaluation would be for finding the optimum. Expected Improvement (EI) selects the next evaluation point by maximising the expected improvement over the current best observed objective value. Let $f_{\max}$ denote the best (i.e., maximal) observed function value so far, and let the Gaussian process posterior at a candidate point $x$ have predictive mean $\mu(x)$ and standard deviation $\sigma(x)$. The improvement at $x$ is defined as $I(x) = \max\{ f(x) - f_{\max}, 0 \}$. Since $f(x)$ is modelled by the GP as normally distributed, the expected improvement has the closed-form expression
\begin{align}
\mathrm{EI}(x) = \mathbb{E}[I(x)]
={}& (\mu(x) - f_{\max}) \, \Phi\!\left( \frac{\mu(x) - f_{\max}}{\sigma(x)} \right)\notag\\
&+ \sigma(x) \, \phi\!\left( \frac{\mu(x) - f_{\max}}{\sigma(x)} \right),
\end{align}
where $\Phi(\cdot)$ and $\phi(\cdot)$ denote the standard normal cumulative distribution function and probability density function, respectively. This formulation naturally balances exploitation (sampling near the current best) and exploration (sampling where uncertainty is high).

\subsection{Constrained Knowledge Gradient}
\label{sec:cKG}
The idea of the \textit{unconstrained} Knowledge Gradient (KG) acquisition function \cite{Scott2011TheRegression_2} is to compute the expectation of the difference between the  maximum of the current posterior mean of the GP surrogate model, $\mu^n(.)$, and the maximum of the new posterior mean, $\mu^{n+1}(.)$, after we sampled at a point $x$, i.e.,

\begin{align}
\label{KG}
\text{KG}(x)={}&\mathbb{E}\big[ \max_{x' \in \mathcal{X}} \{\mu_y^{n+1}(x') \}\notag\\
&- \max_{x' \in \mathcal{X}} \{ \mu_y^n(x') \}  \vert x_{n+1}=x\big].
\end{align}

As this cannot be computed analytically, different numerical approaches have been proposed, see \citet{Ungredda2022EfficientOptimization_2}.

In \cite{Ungredda2024BayesianProblems_2}, KG was extended to the case of
fully coupled constraints by learning a separate GP for each constraint
and considering the impact of an evaluation on the quality of the
recommended solution. The posterior performance of a design is defined as
\[
G^n(x)
=
\mu_y^n(x)\mathrm{PF}^n(x)
+
M\bigl(1-\mathrm{PF}^n(x)\bigr),
\]
where \(M\) is the value assigned to an infeasible solution. The
recommended solution is therefore
\[
x_r^n
=
\arg\max_{x\in\mathcal{X}} G^n(x).
\]

The difference between the best performance after an additional
evaluation and the updated performance of the current recommendation
gives the following acquisition function:
\begin{align}
\mathrm{cKG}(x)
=
\mathbb{E}\left[
\max_{x'\in\mathcal{X}} G^{n+1}(x')
-
G^{n+1}(x_r^n)
\,\middle|\,
x_{n+1}=x
\right].
\end{align}

Since the maximisation includes \(x_r^n\), the acquisition value is
non-negative over the entire design space. This acquisition function quantifies the benefit of the next sampling
location by accounting not only for the posterior objective mean
weighted by the probability of feasibility, but also for how new
information about the constraints may change the estimated feasibility
of the current recommendation \(x_r^n\). When \(M=0\), the performance
function reduces to the usual mean-times-feasibility formulation. In the
absence of constraints, \(\mathrm{PF}^n(x)=1\) for every \(x\), and cKG
reduces to the standard KG acquisition function.

\section{Synthetic Test Functions}
\label{Appendix:testfuncs}
\begin{figure}[!ht]
    \includegraphics[width=\linewidth]{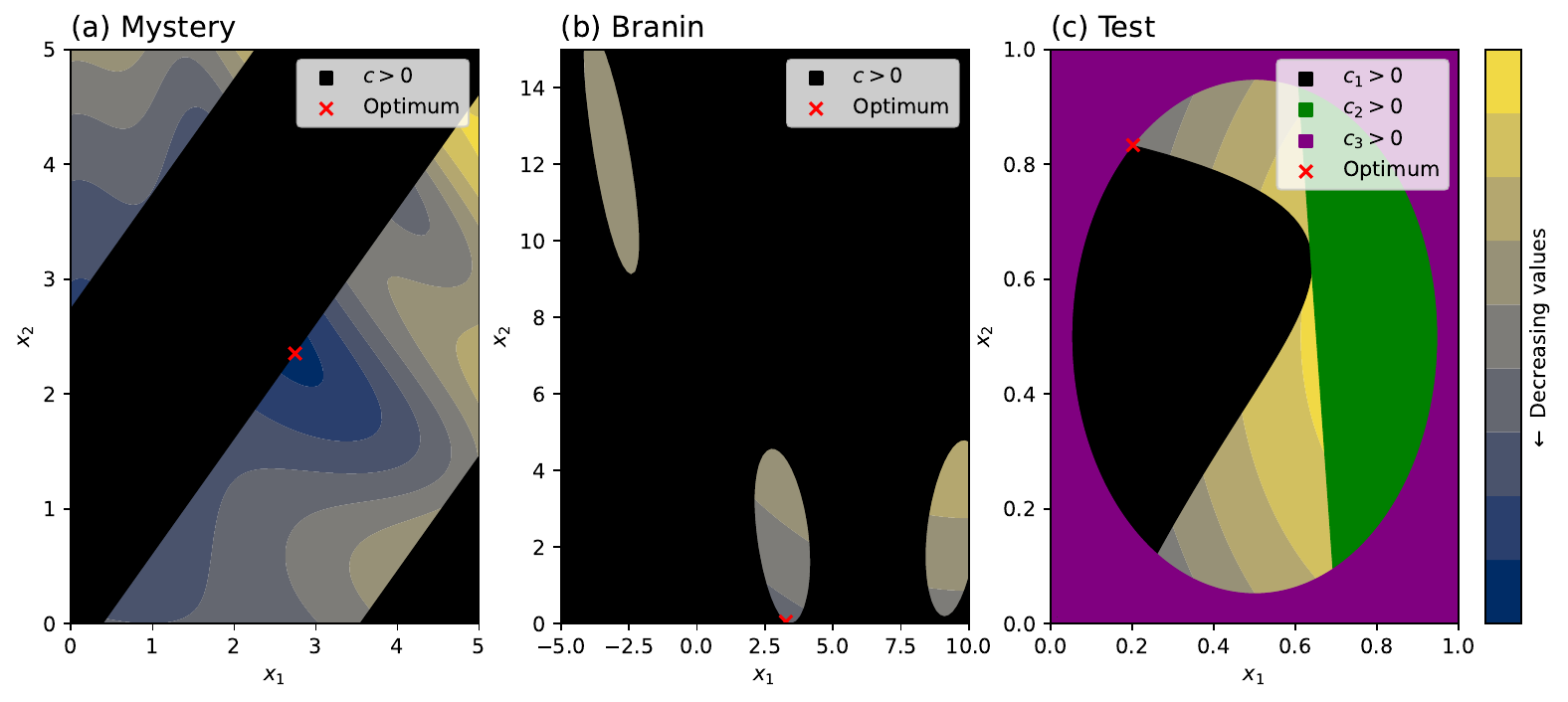}
    \caption{Landscapes of the benchmark problems. The red cross indicates the location of the optimal location. \textbf{(a)} Mystery. \textbf{(b)} Constrained Branin. \textbf{(c)} Test Function.}
    \label{fig:landscapes}
\end{figure}
\subsection{Mystery Function} \label{app:mystery}
A two-dimensional problem with objective
\begin{align*}
\max_x f(x)={}&-2-0.01(x_2-x_1^2)^2 -(1-x_1)^2\\
&- 2(2-x_2)^2 -7\sin(0.5x_1)\sin(0.7x_1x_2),
\end{align*}
subject to the one constraint
\[
c = -\sin\left(x_1-x_2-\frac{\pi}{8}\right) \leq 0,
\]
on the domain
\[
x_1 \in [0,5], x_2 \in [0,5].
\]

In this problem, the penalty is $M= -40.0$

\subsection{Constrained Branin Function} \label{app:branin}
A two-dimensional problem with objective
\[
\max_x f(x)=(x_1-10)^2+(x_2-15)^2,
\]
subject to the one constraint
\begin{align*}
c ={}& \left(x_2 - \frac{5.1}{4\pi^2}x_1^2 + \frac{5}{\pi}x_1-6\right)^2\\
&+10\left(1-\frac{1}{8\pi}\right)\cos(x_1) + 5 \leq 0
\end{align*}
on the domain
\[
x_1 \in [-5,10], x_2 \in [0,15].
\]

The objective is a simple quadratic function, but the Branin function is treated as a constraint \cite{Sasena2002FlexibilityApproximations_2}. In this problem, the penalty is $M=-4.0$

\subsection{Test Function 2} \label{app:test_func_2} A two-dimensional problem with objective \[
\max_x f(x)=(x_1-1)^2 +(x_2-0.5)^2,
\] subject to the three constraints \[
c_1 = ((x_1-3)^2 + (x_2+1)^2) \exp\left(-x_2^7\right) -12 \leq 0,
\] \[
c_2 = 10x_1+x_2-7 \leq 0,
\]
\[
c_3 = (x_1-0.5)^2 + (x_2-0.5)^2 -0.2 \leq 0,
\]
on the domain
\[
x_1 \in [0,1], x_2 \in [0,1].
\]

For this problem, we set the penalty to $M=-4.0$. In the noisy experiments, the observation-noise standard deviation is approximately $20\%$ of the corresponding signal standard deviation, yielding
\[
\sigma_{\epsilon,1}^{2}=0.1642,\qquad
\sigma_{\epsilon,2}^{2}=0.3367,\qquad
\sigma_{\epsilon,3}^{2}=0.0004.
\]
All configurations additionally include noise in the objective,
$\sigma_{\epsilon,0}^{2}=0.0038$, and two dummy constraints, one of which is strongly noisy with
$\sigma_{\epsilon,5}^{2}=4.0$.

\subsection{Pressure Vessel Design} \label{app:pressure_vessel}
A four-dimensional engineering design problem with objective
\begin{align*}
\min_x f(x)={}&
0.6224x_1x_3x_4
+1.7781x_2x_3^2\\
&+3.1661x_1^2x_4
+19.84x_1^2x_3,
\end{align*}
subject to the four constraints
\[
c_1=-x_1+0.0193x_3\leq 0,
\]
\[
c_2=-x_2+0.00954x_3\leq 0,
\]
\[
c_3=-\pi x_3^2x_4-\frac{4}{3}\pi x_3^3+1296000\leq 0,
\]
and
\[
c_4=x_4-240\leq 0,
\]
on the domain
\[
x_1,x_2\in[0,10],\qquad
x_3\in[10,50],\qquad
x_4\in[150,200].
\]

The variables \(x_1\) and \(x_2\), representing the vessel-shell and
head thicknesses, respectively, are discretised in increments of
\(0.0625\). In the implementation, they are rounded to their nearest
admissible value before evaluating the objective function. Under the bounds used, the fourth constraint is redundant because \(x_4\leq 200<240\). In this problem, the penalty is $M=-269000.0$

\subsection{Speed Reducer Design} \label{app:speed_reducer}
A seven-dimensional engineering design problem with objective,
\begin{align*}
\min_x f(x)={}&
0.7854x_1x_2^2
\left(3.3333x_3^2+14.9334x_3-43.0934\right)\\
&-1.508x_1\left(x_6^2+x_7^2\right)
+7.4777\left(x_6^3+x_7^3\right)\\
&+0.7854\left(x_4x_6^2+x_5x_7^2\right),
\end{align*}
subject to the eleven constraints
\[
c_1=\frac{27}{x_1x_2^2x_3}-1\leq 0,
\]
\[
c_2=\frac{397.5}{x_1x_2^2x_3^2}-1\leq 0,
\]
\[
c_3=\frac{1.93x_4^3}{x_2x_3x_6^4}-1\leq 0,
\]
\[
c_4=\frac{1.93x_5^3}{x_2x_3x_7^4}-1\leq 0,
\]
\[
c_5=
\frac{1}{0.1x_6^3}
\sqrt{
\left(\frac{745x_4}{x_2x_3}\right)^2
+16.9\times10^6
}
-1100
\leq 0,
\]
\[
c_6=
\frac{1}{0.1x_7^3}
\sqrt{
\left(\frac{745x_5}{x_2x_3}\right)^2
+157.5\times10^6
}
-850
\leq 0,
\]
\[
c_7=x_2x_3-40\leq 0,
\]
\[
c_8=5-\frac{x_1}{x_2}\leq 0,
\]
\[
c_9=\frac{x_1}{x_2}-12\leq 0,
\]
\[
c_{10}=\frac{1.5x_6+1.9}{x_4}-1\leq 0,
\]
and
\[
c_{11}=\frac{1.1x_7+1.9}{x_5}-1\leq 0,
\]
on the domain
\begin{align*}
x_1&\in[2.6,3.6],&
x_2&\in[0.7,0.8],&
x_3&\in[17,28],\\
x_4&\in[7.3,8.3],&
x_5&\in[7.8,8.3],&
x_6&\in[2.9,3.9],\\
&&x_7&\in[5.0,5.5].
\end{align*}

The implementation treats all seven design variables as continuous,
including \(x_3\). In this problem, the penalty is $M=-4500.0$

\subsection{Constrained CNN Hyperparameter Optimisation}
\label{app:cnn}

We consider a five-dimensional discrete hyperparameter optimisation
problem based on a two-layer convolutional neural network trained on a
class-imbalanced version of CIFAR-10. A candidate configuration is
defined by
\[
x=(\eta,B,n_1,n_2,\rho),
\]
where \(\eta\) is the learning rate, \(B\) is the batch size,
\(n_1\) and \(n_2\) are the numbers of output channels in the two
convolutional layers, and \(\rho\) controls the strength of class
reweighting during training. Larger values of \(\rho\) place greater
emphasis on under-represented classes, while \(\rho=0\) corresponds to
uniform class weighting.

The objective is to maximise the overall validation accuracy. The
optimisation is subject to a minimum recall of \(0.5\) for each of the
ten classes,
\[
c_k(x)=0.5-R_k(x)\leq 0,
\qquad k=1,\ldots,10,
\]
where \(R_k(x)\) denotes the recall for class \(k\).

Following~\cite{Nguyen2024OptimisticConstraints}, the admissible
hyperparameter values are
\[
\eta\in
\left\{
10^{-3},10^{-2},10^{-1},1
\right\},
\qquad
B\in\{32,64,128,256\},
\]
\[
n_1,n_2\in\{8,16,32,64\},
\qquad
\rho\in\{0,0.1,0.2,\ldots,1.9\}.
\]

In our implementation, the optimisation algorithm operates over the
continuous normalised domain
\(
z=(z_1,\ldots,z_5)\in[0,1]^5.
\)
Before evaluation, each component of \(z\) is first linearly rescaled
from \([0,1]\) to the lower and upper bounds of its corresponding
hyperparameter. For the learning rate, batch size, and convolutional
channel counts, the rescaled values are then represented on logarithmic
scales---base \(10\) for the learning rate and base \(2\) for the
remaining three variables---before being mapped to the nearest
admissible discrete value. The parameter \(\rho\) is rescaled linearly
to its range \([0,1.9]\) and similarly mapped to the nearest admissible
value. This transformation allows the optimisation to be performed over
a continuous unit hypercube while preserving the original discrete
hyperparameter domain.

Before being returned to the optimisation algorithm, each accuracy and
recall value is transformed using the logit function
\[
\ell(p)=\log\left(\frac{p}{1-p}\right),
\]
which maps outputs bounded in \((0,1)\) to unconstrained real-valued
quantities that are more suitable for surrogate modelling. The
transformed objective is therefore
\[
\widetilde{f}(x)=\ell(A(x)).
\]

Since the logit transformation is strictly increasing, it preserves the
ordering of objective values and, when applied consistently to the
constraint values and thresholds, leaves the original feasibility
conditions unchanged. In this problem, we set $M=-3$ which is equivalent to having a value of infeasibility of 0.047426 in the original score scale. 

A single training run produces the validation accuracy and all ten
class recalls at the same time, so the computing resources required to
evaluate a configuration do not depend on which source is selected. In
the decoupled setting, only the selected output is revealed to the
optimisation algorithm, and the cost of sampling a source represents
the cost of querying that output rather than the computing resources
used to obtain it.

\subsection{Modified BOLT Data-Mixture Benchmark}
\label{app:bolt}

We consider a constrained data-mixture optimisation problem derived
from the BOLT data-mixture benchmark~\cite{Chew2026BOLT}. The problem
optimises the curriculum used to fine-tune a Qwen3-4B language model
using data from three domains: instruction following, mathematics, and
code. Training is divided into two stages, corresponding to tokens
\(0\)--\(5\)M and \(5\)--\(10\)M, with a separate mixture of the three
domains selected at each stage.

The performance of a curriculum is characterised by three metrics:
IFEval for instruction-following performance, MATH-500 for mathematical
reasoning, and MBPP+ for code generation. In our constrained
formulation, the objective is to maximise the MATH-500 score while
requiring the IFEval and MBPP+ scores to exceed prescribed thresholds.
Denoting these scores by \(s_{\mathrm{IF}}\),
\(s_{\mathrm{Math}}\), and \(s_{\mathrm{Code}}\), respectively, the
problem is
\[
\max_z s_{\mathrm{Math}}(T(z)),
\]
subject to
\[
s_{\mathrm{IF}}(T(z))\geq\tau_{\mathrm{IF}},
\qquad
s_{\mathrm{Code}}(T(z))\geq\tau_{\mathrm{Code}}.
\]

The thresholds were
determined once from a frozen reference set of \(N=20{,}000\)
scrambled-Sobol designs. If
\(\{z^{(r)}\}_{r=1}^{N}\) denotes this set, then
\[
\tau_{\mathrm{IF}}
=
\operatorname{Quantile}_{0.775}
\left(
\left\{
s_{\mathrm{IF}}(T(z^{(r)}))
\right\}_{r=1}^{N}
\right)
=
0.5283,
\]
and
\[
\tau_{\mathrm{Code}}
=
\operatorname{Quantile}_{0.775}
\left(
\left\{
s_{\mathrm{Code}}(T(z^{(r)}))
\right\}_{r=1}^{N}
\right)
=
0.8147.
\]
Thus, a curriculum is feasible only if its IFEval score is at least
\(0.5283\) and its MBPP+ score is at least \(0.8147\). After applying
the logit transformation, the corresponding thresholds used by the
implemented benchmark are
\[
\ell(\tau_{\mathrm{IF}})=0.1134,
\qquad
\ell(\tau_{\mathrm{Code}})=1.4811.
\]

Each training stage requires the proportions assigned to instruction,
mathematics, and code data to be non-negative and sum to one. Rather
than treating these simplex conditions as unknown constraints, they
are enforced directly through the parameterisation of the design
space. The optimisation algorithm operates over
\[
z=(u_1,v_1,u_2,v_2)\in[0,1]^4.
\]
For each training stage \(j\in\{1,2\}\), the corresponding data mixture
is defined as
\[
p(u_j,v_j)
=
\left(
u_j,\,
(1-u_j)v_j,\,
(1-u_j)(1-v_j)
\right),
\]
where the three components represent the proportions of
instruction-following, mathematics, and code data, respectively. The
complete two-stage curriculum is therefore
\begin{align*}
T(z)=\big(&u_1,\,
(1-u_1)v_1,\,
(1-u_1)(1-v_1),\\
&u_2,\,
(1-u_2)v_2,\,
(1-u_2)(1-v_2)\big).
\end{align*}
By construction, the three proportions at each stage are non-negative
and sum to one. The problem can therefore be represented as a
four-dimensional box-constrained problem without explicitly modelling
the two simplex conditions.

As in the CNN benchmark, the three performance scores are transformed
using the logit function before being returned to the optimisation
algorithm. The implemented problem is therefore
\[
\max_{z\in[0,1]^4}
f(z)
=
\ell\left(s_{\mathrm{Math}}(T(z))\right),
\]
subject to
\[
c_1(z)
=
\ell(\tau_{\mathrm{IF}})
-
\ell\left(s_{\mathrm{IF}}(T(z))\right)
\leq 0,
\]
and
\[
c_2(z)
=
\ell(\tau_{\mathrm{Code}})
-
\ell\left(s_{\mathrm{Code}}(T(z))\right)
\leq 0.
\]
Since the logit transformation is strictly increasing, it preserves
both the ordering of objective values and the original feasibility
conditions.

Function values are obtained from the deterministic BOLT data-mixture
emulator, which predicts IFEval, MATH-500, and MBPP+ performance from
the specified two-stage curriculum. The emulator was trained using more
than \(3{,}000\) configurations obtained from Qwen3-4B fine-tuning
experiments. Although the underlying emulator computes all three metrics jointly,
only the source selected for evaluation is revealed to the optimisation
algorithm. As in the CNN benchmark, the cost of sampling a source
therefore represents the cost of querying that output and not the
computing resources used by the emulator. The benchmark is deterministic and no additional
observation noise is introduced.

As in the CNN
benchmark, we set the infeasibility penalty to \(M=-3\), corresponding
to a penalised transformed performance of \(-3\), or approximately
\(0.047426\) on the original score scale.

\section*{Acknowledgements}
The consistency proof was developed with assistance from Claude Opus 5.5. The authors have verified every step and take full responsibility for its correctness.

\end{document}